\documentclass[letterpaper]{article}
\usepackage{sdl-preprint}
\usepackage[T1]{fontenc}
\usepackage{microtype}
\usepackage{graphicx}
\usepackage{amsmath,amssymb}
\usepackage{booktabs,array}
\usepackage[table]{xcolor}
\usepackage{enumitem}
\usepackage{algorithm,algorithmic}
\usepackage{caption}
\usepackage[hidelinks]{hyperref}
\hypersetup{
  pdftitle={Learning Where to Adapt: Sparse Delta Learning for Online Test-Time Adaptation},
  pdfauthor={Yachen Gao, Kengyi Wang, Wenxiao Wu, Yanwei Fu, Xinwei Sun},
  pdfsubject={Online test-time adaptation},
  pdfkeywords={Sparse Delta Learning, online test-time adaptation, structured sparsity}
}

\definecolor{darkgbest}{gray}{0.7}
\newcommand{\gb}[1]{\cellcolor{darkgbest}#1}
\newcommand{\best}[1]{\textbf{#1}}
\newcommand{\sgb}[1]{\cellcolor{darkgbest}\textbf{#1}}

\title{Learning Where to Adapt:\\
Sparse Delta Learning for Online Test-Time Adaptation}
\author{Yachen Gao\textsuperscript{1,2}\quad
Kengyi Wang\textsuperscript{1}\quad
Wenxiao Wu\textsuperscript{2,3}\quad
Yanwei Fu\textsuperscript{1,2}\quad
Xinwei Sun\textsuperscript{1}}
\affiliations{\textsuperscript{1}Fudan University\qquad
\textsuperscript{2}Shanghai Innovation Institute\\[2pt]
\textsuperscript{3}Huazhong University of Science and Technology}

\begin{document}
\maketitle

\begin{abstract}
Modern learning systems are often trained in controlled or simulated
environments but deployed under shifting real-world conditions, creating a
persistent training--deployment gap.
Online Test-Time Adaptation (OTTA) addresses this gap by updating models from
unlabeled target data, yet existing methods mainly focus on \emph{how} to
adapt while largely fixing \emph{where} updates occur.
We introduce \textbf{Sparse Delta Learning (SDL)}, which formulates OTTA as
budgeted support learning over structured parameter groups.
SDL separates support discovery from parameter adaptation.
In the first stage, a dense functional update is coupled with a group-sparse
structural variable, and Group Split-LBI traces an inverse-scale-space path
to discover a data-dependent support under an explicit group budget.
In the second stage, SDL initializes adaptation with the Stage-1 change
inside the discovered support, applies the original TTA optimizer only within
that support, and writes the refined update back to the persistent model.
This formulation leaves the base adaptation objective unchanged and extends
to fully connected, convolutional, and Transformer parameters through
architecture-specific group definitions.
On VisDA-C with DeiT-S/16 and SHOT, SDL improves final offline mean per-class
accuracy by $14.29$ percentage points over the strongest budget-matched
sparse baseline while updating only $0.0213\%$ of the model.
\end{abstract}

\section{Introduction}

Modern learning systems are increasingly deployed beyond the conditions
represented in their training data.
The mismatch between training and deployment is especially visible in
embodied intelligence, particularly in robotics, where simulation is widely
used to train and test robotic systems before real-world deployment.
Differences between simulated and real environments in sensing, dynamics,
actuation, and system modeling create a persistent sim-to-real gap
\citep{aljalbout2026reality}.
More broadly, deployed models must cope with evolving, unlabeled target
distributions without repeated retraining.
Test-Time Adaptation (TTA) addresses this problem by updating a pre-trained
model directly from unlabeled test data during inference
\citep{liang2025comprehensive}.

We focus on online test-time adaptation (OTTA), where target batches arrive
sequentially and each batch is observed once
\citep{liang2025comprehensive}.
After adapting to the current batch, the updated model is carried forward to
the next one.
Each adaptation step therefore affects both the current prediction and the
starting point for all subsequent updates.
Adaptation decisions in OTTA are thus cumulative rather than isolated.

Much of the TTA literature has focused on \emph{how} the model should adapt.
Existing methods design adaptation signals through entropy minimization
\citep{wang2020tent}, information maximization and pseudo-labeling
\citep{liang2020we}, or more conservative entropy-based objectives
\citep{zhang2025come}.
For online streams, restoration and regularization are further used to
stabilize accumulated updates
\citep{wang2022cotta,niu2022efficient}.
Recent work has also begun to control the update scope explicitly, for
example through parameter-selective masks or dedicated adaptation modules
\citep{tian2024parameter,kim2026buffer}.
Together, these works show that the update scope is itself an important
design axis.

Existing selective approaches typically define the update scope through
a specific module, masking criterion, or architectural design.
In contrast, we formulate the adaptation support as a budget-constrained
variable learned from each incoming target batch.
In OTTA, both the incoming data and the model state evolve along the stream,
so the useful update directions may also change from one batch to the next.
This motivates learning the adaptation support together with each
test-time update.

The choice of adaptation support becomes especially important under a
limited update budget.
Even with the same adaptation objective and the same number of active
parameter groups, performance can depend strongly on where that budget is
placed.
We therefore argue that OTTA should learn not only \emph{how} to update a
model, but also \emph{where} those updates should occur.
We formulate this as a \emph{budgeted support-learning} problem over
structured parameter groups.

\begin{figure*}[t]
  \centerline{\includegraphics[width=\textwidth]{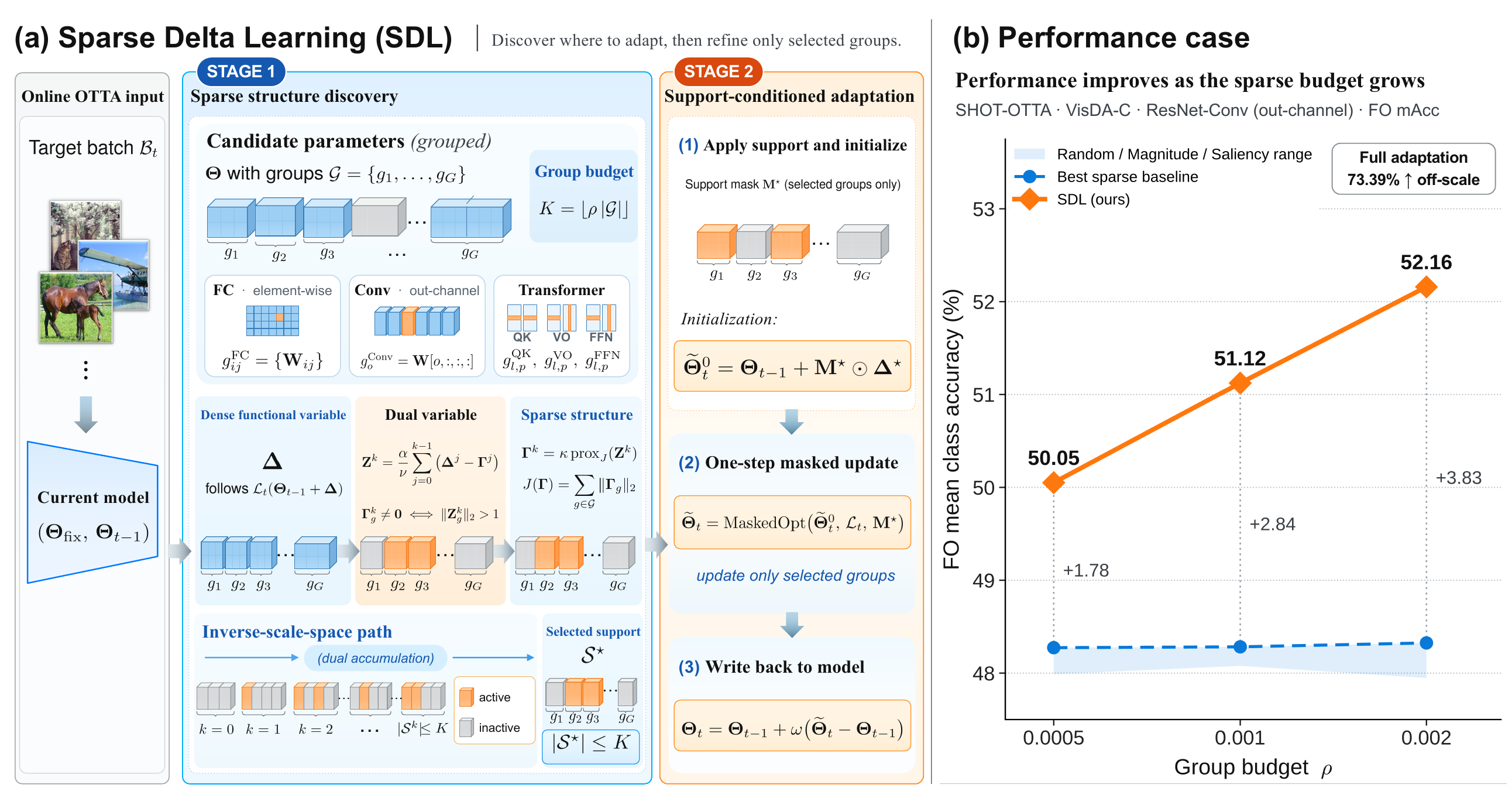}}
  \caption{
  \textbf{Overview of Sparse Delta Learning (SDL).}
  \textbf{(a)} For each target batch, SDL follows an inverse-scale-space
  path to select a budgeted support of parameter groups, then adapts only
  these groups and writes the sparse update back to the online model.
  The grouping applies to fully connected, convolutional, and Transformer
  layers.
  \textbf{(b)} In a representative SHOT experiment on VisDA-C with the ResNet Conv track, SDL consistently outperforms the strongest sparse baseline,
  with the margin increasing from $1.78$ to $3.83$ percentage points as
  the group budget $\rho$ grows.
  }
  \label{fig:overview}
\end{figure*}

We introduce \textbf{Sparse Delta Learning (SDL)} to solve this problem.
As illustrated in Figure~\ref{fig:overview}, SDL separates support discovery
from parameter adaptation.
In Stage~1, Group Split Linearized Bregman Iteration (Group Split-LBI) traces an inverse-scale-space path over candidate
parameter groups and discovers a support under an explicit group budget
\citep{burger2006nonlinear,osher2016sparse,fu2020dessilbi}.
In Stage~2, SDL applies the original TTA optimizer only within the discovered
support and writes the resulting update back to the persistent online model.
The base adaptation objective remains unchanged; SDL determines where that
objective is allowed to act.
The same optimization framework applies across architectures, with scalar
connections as groups for fully connected layers, output channels for
convolutional layers, and QK, VO, and FFN coordinates for Transformers.

Our contributions are threefold:
\begin{itemize}[leftmargin=8pt]

    \item
    We formulate OTTA as a \emph{budgeted support-learning} problem, where
    the adaptation support is inferred from the current target data rather
    than fixed in advance.

    \item
    We propose a two-stage SDL framework that combines Group Split-LBI
    support discovery with support-conditioned adaptation.
    A unified formulation applies to fully connected, convolutional, and
    Transformer layers through architecture-specific parameter groups.

    \item
    We evaluate SDL with SHOT and COME on Office-31 and VisDA-C using
    ResNet and DeiT backbones.
    Across architectures and budgets, SDL consistently outperforms
    budget-matched random, magnitude, and saliency selection under SHOT,
    while remaining competitive under COME.
    On VisDA-C with DeiT-S/16 and SHOT at $\rho=0.001$, SDL improves final
    offline mean per-class accuracy by $14.29$ percentage points over the
    strongest sparse baseline while updating only $0.0213\%$ of the model.

\end{itemize}

\section{Related Work}

\textbf{Test-Time Adaptation.}
TTA adapts a pre-trained model using unlabeled target data during inference.
Representative methods use entropy minimization
\citep{wang2020tent}, information maximization and pseudo-labeling
\citep{liang2020we}, or conservative entropy-based objectives
\citep{zhang2025come}.
For online adaptation, CoTTA uses stochastic restoration
\citep{wang2022cotta}, EATA combines sample selection with Fisher-based
regularization
\citep{niu2022efficient}, and NCTTA combines entropy minimization with contrastive feature–classifier alignment \citep{chen2026neural}.
This line of work primarily studies the adaptation objective and its
stability.
SDL instead learns the parameter support on which the chosen objective acts.

\textbf{Selective Adaptation.}
Recent work explicitly controls the test-time update scope.
PSMT uses Fisher information to construct selective parameter masks
\citep{tian2024parameter}, while Buffer TTA introduces dedicated trainable
buffer layers and keeps the backbone fixed
\citep{kim2026buffer}.
SDL instead treats the adaptation support as a per-batch, group-structured
variable learned from target data under an explicit budget.

\textbf{Linearized Bregman Iteration and Structured Sparsity.}
Linearized Bregman Iteration and inverse-scale-space methods trace
sparse-to-dense solution paths
\citep{osher2005iterative,burger2006nonlinear,osher2016sparse}.
DessiLBI extends this principle to structured sparsity in deep networks
through variable splitting and differential-inclusion dynamics
\citep{fu2020dessilbi}.
SPP further applies differential-inclusion paths to structured pruning of
pre-trained Transformers
\citep{ding2025adaptive}.
SDL repurposes this solution-path principle for per-batch adaptation support
discovery rather than model pruning.

\section{Methodology}
\label{sec:method}

Sparse Delta Learning (SDL) learns \emph{where} a model should adapt at
test time.
For each target batch, SDL first traces a sparse structure-discovery path
over candidate parameter groups, and then adapts the model only within the
selected support.
The optimization framework is shared across architectures; different models
only require different definitions of the parameter groups.

\subsection{Problem Setup}
\label{subsec:problem}

We consider online test-time adaptation (OTTA), where unlabeled target data
arrive sequentially as
$\{\mathcal{B}_t\}_{t=1}^{T}$.
Each batch is observed once.
The model adapts on $\mathcal{B}_t$, predicts with the updated parameters,
and carries the resulting model to the next batch.

We divide the model parameters into frozen parameters
$\boldsymbol{\Theta}_{\mathrm{fix}}$ and candidate parameters
$\boldsymbol{\Theta}$.
Only the candidate parameters are adapted.
Let $\boldsymbol{\Theta}_{t-1}$ denote their persistent value before
processing $\mathcal{B}_t$.
SDL directly uses the unsupervised loss of the underlying TTA method,
$\mathcal{L}_t(\boldsymbol{\Theta})=\mathcal{L}_{\mathrm{adp}}(\mathcal{B}_t;\boldsymbol{\Theta}_{\mathrm{fix}},\boldsymbol{\Theta})$.
SDL therefore changes the \emph{adaptation support}, rather than replacing
the base adaptation objective.

Throughout this section, bold uppercase symbols denote parameter tensors or
collections of parameter tensors.

\subsection{Sparse Delta Learning}
\label{subsec:sdl}

\noindent\textbf{Budgeted group-sparse adaptation.}
Let
$\mathcal{G}=\{g_1,\ldots,g_G\}$
be a disjoint partition of the candidate parameters.
A group is the basic unit of structure selection.
For batch $\mathcal{B}_t$, SDL seeks an adaptation support
$\mathcal{S}_t\subseteq\mathcal{G}$.
Given a group budget ratio $\rho$, the maximum number of active groups is $K=\lfloor\rho|\mathcal{G}|\rfloor$.
When group sizes differ, $\rho$ is not the fraction of scalar parameters.

Let $\boldsymbol{\Delta}$ denote an additive change to the candidate
parameters.
For a support $\mathcal{S}$,
$\Pi_{\mathcal{S}}(\boldsymbol{\Delta})$ keeps entries belonging to groups
in $\mathcal{S}$ and sets all remaining entries to zero.
The ideal budgeted adaptation problem is
\begin{equation}
\label{eq:sparse_adaptation}
\min_{\boldsymbol{\Delta},\,\mathcal{S}\subseteq\mathcal{G}}
\mathcal{L}_t
\left(
\boldsymbol{\Theta}_{t-1}
+
\Pi_{\mathcal{S}}(\boldsymbol{\Delta})
\right)
\quad
\mathrm{s.t.}
\quad
|\mathcal{S}|
\le K .
\end{equation}
Directly searching over $\mathcal{S}$ is combinatorial.
SDL instead generates a data-dependent sparse regularization path and uses
the budget to select an early point on that path.

\noindent\textbf{Variable splitting for structure discovery.}
A direct sparse penalty on $\boldsymbol{\Delta}$ would make the same
variable responsible for both fitting the target batch and satisfying the
structural constraint.
SDL separates these two roles.
We introduce a dense functional variable $\boldsymbol{\Delta}$ and a
structural variable $\boldsymbol{\Gamma}$ with the same parameter layout,
and couple them through
\begin{equation}
\label{eq:coupled_loss}
\overline{\mathcal{L}}_t
\left(
\boldsymbol{\Delta},
\boldsymbol{\Gamma}
\right)
=
\mathcal{L}_t
\left(
\boldsymbol{\Theta}_{t-1}
+
\boldsymbol{\Delta}
\right)
+
\frac{1}{2\nu}
\left\|
\boldsymbol{\Delta}
-
\boldsymbol{\Gamma}
\right\|_F^2 ,
\end{equation}
where $\nu>0$ controls how tightly the functional and structural variables
are coupled.

We impose the group penalty $J(\boldsymbol{\Gamma})=\sum_{g\in\mathcal{G}}\|\boldsymbol{\Gamma}_g\|_2$ only on $\boldsymbol{\Gamma}$; for singleton groups it reduces to the $\ell_1$ norm.
Thus, $\boldsymbol{\Delta}$ remains free to follow the adaptation loss,
while $\boldsymbol{\Gamma}$ records which groups have entered the sparse
structure.

\noindent\textbf{Inverse-scale-space structure path.}
Following inverse-scale-space dynamics
\citep{burger2006nonlinear,osher2016sparse, huang2016split, fu2020dessilbi},
we introduce a dual variable $\mathbf{Z}$ and consider the following dynamics starting from $\boldsymbol{\Delta}(0)=
 \boldsymbol{\Gamma}(0)=
 \mathbf{Z}(0)=\mathbf{0}$,
\begin{equation}
\label{eq:differential_inclusion}
\begin{aligned}
\frac{\dot{\boldsymbol{\Delta}}(s)}{\kappa}
&=
-
\nabla_{\boldsymbol{\Delta}}
\overline{\mathcal{L}}_t
\left(
\boldsymbol{\Delta}(s),
\boldsymbol{\Gamma}(s)
\right),
\\
\dot{\mathbf{Z}}(s)
&=
-
\nabla_{\boldsymbol{\Gamma}}
\overline{\mathcal{L}}_t
\left(
\boldsymbol{\Delta}(s),
\boldsymbol{\Gamma}(s)
\right),
\\
\mathbf{Z}(s)
&\in
\partial
\left[
J\!\left(\boldsymbol{\Gamma}(s)\right)
+
\frac{1}{2\kappa}
\left\|
\boldsymbol{\Gamma}(s)
\right\|_F^2
\right],
\end{aligned}
\end{equation}
where $s$ is algorithmic time and $\kappa>0$ balances the $\ell_1$ and $\ell_2$ regularization in the elastic-net penalty.
The dynamics couple the updates of the dense parameter $\boldsymbol{\Delta}$ and the sparse parameter $\boldsymbol{\Gamma}$. The dense parameter follows a gradient descent flow and fits the data better as the iteration proceeds. Through the $\ell_2$ coupling term in Eq.~(\ref{eq:coupled_loss}), it drives the sparse parameter to select important groups. Specifically, starting from $\mathbf{Z}(0)=\mathbf{0}$, the dual variables of these groups surpass the threshold value $1$, and the corresponding groups of $\boldsymbol{\Gamma}$ become nonzero. Groups selected earlier are more important. This is called the \emph{inverse scale space} property, which has been established in \cite{osher2005iterative, osher2016sparse} and discussed in \citet{fu2020dessilbi} and \citet{ding2025adaptive}.

\noindent\textbf{Group Split-LBI discretization.}
SDL solves Eq.~(\ref{eq:differential_inclusion}) with Split LBI~\citep{huang2016split}, a discrete approximation of these dynamics.
With step size $\alpha$, one step is
\begin{equation}
\label{eq:group_lbi}
\begin{aligned}
\boldsymbol{\Delta}^{k+1}
&=\boldsymbol{\Delta}^{k}
-\alpha\kappa\,\nabla_{\boldsymbol{\Delta}}
\overline{\mathcal{L}}_t(\boldsymbol{\Delta}^{k},\boldsymbol{\Gamma}^{k}),
\\
\mathbf{Z}^{k+1}
&=\mathbf{Z}^{k}
-\alpha\,\nabla_{\boldsymbol{\Gamma}}
\overline{\mathcal{L}}_t(\boldsymbol{\Delta}^{k},\boldsymbol{\Gamma}^{k}),
\\
\boldsymbol{\Gamma}^{k+1}
&=\kappa\operatorname{prox}_{J}(\mathbf{Z}^{k+1}).
\end{aligned}
\end{equation}
This discretization has been used to explore structural sparsity when training deep networks~\citep{fu2020dessilbi} and to prune pre-trained Transformers~\citep{ding2025adaptive}.
We use it in the online test-time setting, where the path restarts for every target batch and stops at the budget.
The proximal operator acts on each group as
$[\operatorname{prox}_{J}(\mathbf{Z})]_g=(1-1/\|\mathbf{Z}_g\|_2)_{+}\mathbf{Z}_g$,
where $(x)_+=\max(x,0)$.
Hence $\boldsymbol{\Gamma}^{k}_g\neq\mathbf{0}$ if and only if $\|\mathbf{Z}^{k}_g\|_2>1$.
Because $\mathbf{Z}^{0}=\mathbf{0}$, Eq.~(\ref{eq:group_lbi}) gives
$\mathbf{Z}^{k}_g=(\alpha/\nu)\sum_{j=0}^{k-1}(\boldsymbol{\Delta}^{j}_g-\boldsymbol{\Gamma}^{j}_g)$.
Group activation therefore depends on the gap between $\boldsymbol{\Delta}$ and $\boldsymbol{\Gamma}$ accumulated along the Stage-1 trajectory.
Gaps that keep the same direction reinforce one another and reach the threshold earlier, whereas gaps that change direction partially cancel.
This accumulation distinguishes SDL from selecting groups by a single gradient or a static weight magnitude.

\textbf{Path-based support discovery.}
Unlike a single-step selector based on one local statistic, SDL exposes a
sequence of candidate supports as task-driven changes accumulate along the
Group Split-LBI trajectory.
Because the path is recomputed for each target batch from the current
persistent model, the selected support can vary with the evolving stream.
The group budget then selects a feasible point on this path, while the base
TTA objective determines how parameters within the selected support are
updated.

\noindent\textbf{Budget-constrained early stopping.}
After iteration $k$, SDL extracts the current support as
\begin{equation}
\label{eq:support}
\mathcal{S}^{k}
=
\left\{
g\in\mathcal{G}
:
\|\boldsymbol{\Gamma}^{k}_g\|_2>0
\right\}.
\end{equation}
At each iteration, SDL accepts the current state whenever
$|\mathcal{S}^{k}|\le K$.
If one step produces $|\mathcal{S}^{k}|>K$, that step is discarded and SDL
returns the latest feasible state.
The selected support therefore satisfies $|\mathcal{S}^{\star}|\le K$.
The final support may contain fewer than $K$ groups if the path overshoots.

\noindent\textbf{Support-conditioned adaptation.}
Let $\mathbf{M}^{\star}$ be the coordinate mask induced by $\mathcal{S}^{\star}$.
Stage~2 starts from
$\widetilde{\boldsymbol{\Theta}}_{t}^{\,0}
=
\boldsymbol{\Theta}_{t-1}
+
\mathbf{M}^{\star}\odot\boldsymbol{\Delta}^{\star}$,
where $\odot$ denotes element-wise multiplication.
Only the Stage-1 change inside the discovered support is transferred.

SDL then takes one step of the base adaptation optimizer on $\mathcal{L}_t$.
This step, denoted $\operatorname{MaskedOpt}$ in
Algorithm~\ref{alg:sdl}, updates only the coordinates inside
$\mathbf{M}^{\star}$ and leaves all others fixed.
Stage~1 therefore selects the adaptation structure, while Stage~2 estimates
the task update conditional on that structure.

The refined change is written back as
$
\boldsymbol{\Theta}_{t}
=
\boldsymbol{\Theta}_{t-1}
+
\omega
\left(
\widetilde{\boldsymbol{\Theta}}_{t}
-
\boldsymbol{\Theta}_{t-1}
\right),
$
with $\omega\in(0,1]$.
The local variables $\boldsymbol{\Delta}$, $\boldsymbol{\Gamma}$, and
$\mathbf{Z}$ are then discarded, while $\boldsymbol{\Theta}_{t}$ is carried
to the next target batch.
Support discovery is thus local to each batch, whereas the adapted model
evolves across the target stream.

\textbf{Separating support discovery from adaptation.}
Stage~1 determines which parameter groups should participate in the current
adaptation step, rather than replacing the optimizer of the underlying TTA
method.
Once the support is fixed, Stage~2 returns to the original adaptation
objective and optimizer within that restricted parameter space.
This separation isolates \emph{where} adaptation occurs from \emph{how} the
selected parameters are updated, allowing SDL to be combined with different
TTA objectives without changing their optimization rule.

\textbf{Hyperparameters.}
The Stage-1 path is controlled by the step size $\alpha$, the elastic-net
balance $\kappa$, and the coupling strength $\nu$.
The budget $\rho$ sets structural complexity, and $\omega$ sets how much of
each sparse update the persistent model retains.

\begin{algorithm}[t]
\small
\caption{Sparse Delta Learning for Online Test-Time Adaptation}
\label{alg:sdl}
\begin{algorithmic}[1]

\STATE {\bfseries Input:}
target stream $\{\mathcal{B}_t\}_{t=1}^{T}$;
group partition $\mathcal{G}$;
budget ratio $\rho$;
$\alpha,\kappa,\nu,\omega$;
maximum Stage-1 steps $k_{\max}$

\STATE $K\gets\lfloor\rho|\mathcal{G}|\rfloor$

\FOR{$t=1$ {\bfseries to} $T$}

    \STATE
    $\boldsymbol{\Delta}^{0}\gets\mathbf{0}$,
    $\boldsymbol{\Gamma}^{0}\gets\mathbf{0}$,
    $\mathbf{Z}^{0}\gets\mathbf{0}$,
    $\mathcal{S}^{0}\gets\emptyset$

    \STATE
    $(\boldsymbol{\Delta}^{\star},\mathcal{S}^{\star})
    \gets(\mathbf{0},\emptyset)$

    \STATE $k\gets0$

    \WHILE{$k<k_{\max}$ {\bfseries and} $|\mathcal{S}^{k}|<K$}

        \STATE
        Update $\boldsymbol{\Delta}^{k+1}$,
        $\mathbf{Z}^{k+1}$, and
        $\boldsymbol{\Gamma}^{k+1}$
        using Eq.~(\ref{eq:group_lbi})

        \STATE
        $\mathcal{S}^{k+1}\gets\{g\in\mathcal{G}:\|\boldsymbol{\Gamma}^{k+1}_g\|_2>0\}$

        \IF{$|\mathcal{S}^{k+1}|\le K$}
            \STATE
            $(\boldsymbol{\Delta}^{\star},\mathcal{S}^{\star})
            \gets
            (\boldsymbol{\Delta}^{k+1},\mathcal{S}^{k+1})$
        \ENDIF

        \STATE $k\gets k+1$

    \ENDWHILE

    \STATE
    $\mathbf{M}^{\star}
    \gets
    \operatorname{Mask}(\mathcal{S}^{\star})$

    \STATE
    $\widetilde{\boldsymbol{\Theta}}_{t}^{\,0}
    \gets
    \boldsymbol{\Theta}_{t-1}
    +
    \mathbf{M}^{\star}
    \odot
    \boldsymbol{\Delta}^{\star}$

    \STATE
    $\widetilde{\boldsymbol{\Theta}}_{t}
    \gets
    \operatorname{MaskedOpt}
    (
    \widetilde{\boldsymbol{\Theta}}_{t}^{\,0},
    \mathcal{L}_t,
    \mathbf{M}^{\star}
    )$

    \STATE
    $\boldsymbol{\Theta}_{t}
    \gets
    \boldsymbol{\Theta}_{t-1}
    +
    \omega
    (
    \widetilde{\boldsymbol{\Theta}}_{t}
    -
    \boldsymbol{\Theta}_{t-1}
    )$

    \STATE
    Predict $\mathcal{B}_t$ using
    $(\boldsymbol{\Theta}_{\mathrm{fix}},
    \boldsymbol{\Theta}_{t})$

\ENDFOR

\end{algorithmic}
\end{algorithm}

\subsection{Architecture-Specific Instantiations}
\label{subsec:architecture}

\textbf{Grouping principle.}
Across architectures, we define groups around parameters that jointly
implement one computational unit.
This choice makes the support correspond to a structured adaptation decision
rather than an arbitrary collection of individual weights.
The granularity of that decision follows the architecture: scalar
connections for fully connected layers, output feature channels for
convolutional layers, and coupled attention or hidden coordinates for
Transformers. The SDL optimization itself is unchanged across these cases, and only the partition $\mathcal{G}$ depends on
the architecture.

\noindent\textbf{Fully connected layers.}
Consider a fully connected layer
$\mathbf{y}=\mathbf{W}\mathbf{x}+\mathbf{b}$.
Each scalar weight and bias forms one group:
\begin{equation}
\label{eq:fc_groups}
g_{ij}^{\mathrm{FC}}
=
\{\mathbf{W}_{ij}\},
\qquad
g_{i}^{b}
=
\{\mathbf{b}_{i}\}.
\end{equation}
The group penalty therefore reduces to element-wise $\ell_1$ sparsity,
and SDL selects individual FC connections for adaptation.

\noindent\textbf{Convolutional layers.}
Consider a convolutional kernel
$\mathbf{W}\in
\mathbb{R}^{C_{\mathrm{out}}\times C_{\mathrm{in}}\times k_h\times k_w}$.
We define one group for each output channel:
\begin{equation}
\label{eq:conv_group}
g_o^{\mathrm{Conv}}
=
\mathbf{W}[o,:,:,:],
\qquad
o=1,\ldots,C_{\mathrm{out}}.
\end{equation}
All kernel weights that produce one output feature map are therefore
selected together, and the budget $\rho$ is measured over output-channel groups.

\noindent\textbf{Transformer layers.}
Consider Transformer block $l$ with hidden width $d$.
Let $\mathbf{W}^{(l)}_Q$, $\mathbf{W}^{(l)}_K$, $\mathbf{W}^{(l)}_V$, and
$\mathbf{W}^{(l)}_O$ denote its attention projections.
For each attention coordinate $p$, we define
\begin{equation}
\label{eq:transformer_attention_groups}
g^{\mathrm{QK}}_{l,p}
=
\left\{
\mathbf{W}^{(l)}_Q[p,:],
\mathbf{W}^{(l)}_K[p,:]
\right\},
\qquad
g^{\mathrm{VO}}_{l,p}
=
\left\{
\mathbf{W}^{(l)}_V[p,:],
\mathbf{W}^{(l)}_O[:,p]
\right\}.
\end{equation}
The QK group collects query and key parameters associated with the same
attention coordinate, while the VO group couples the parameters that write
to and read from the same value coordinate.

For the FFN $\mathbf{h}=\mathbf{W}^{(l)}_2\phi(\mathbf{W}^{(l)}_1\mathbf{x})$,
we define one group for each hidden coordinate $p$:
\begin{equation}
\label{eq:transformer_ffn_group}
g^{\mathrm{FFN}}_{l,p}
=
\left\{
\mathbf{W}^{(l)}_1[p,:],
\mathbf{W}^{(l)}_2[:,p]
\right\}.
\end{equation}
This group contains the parameters that write to and read from one FFN
hidden coordinate.

\section{Experiments}
\label{sec:experiments}

\subsection{Experimental Setup}
\label{subsec:experimental_setup}

\noindent\textbf{Datasets and metrics.}
We evaluate SDL on Office-31~\citep{saenko2010adapting} and
VisDA-C~\citep{peng2017visda}.
Office-31 contains 31 object categories from three domains:
Amazon (A), DSLR (D), and Webcam (W).
We evaluate all six directed domain transfers and report their mean
classification accuracy.
VisDA-C contains 12 categories and defines a synthetic-to-real transfer from
the training split to the validation split.
Because its class frequencies are uneven, we use mean per-class accuracy
(mAcc) as the primary metric.

\noindent\textbf{Online protocol.}
We use one-pass online test-time adaptation (OTTA).
Target batches are processed sequentially in a fixed stream, each batch is
used for one adaptation event, and the updated model is carried to the next
batch.
We report two complementary metrics.
\emph{Post-update accuracy} (PU) evaluates each batch immediately after its
adaptation step, without any additional parameter update.
\emph{Final offline accuracy} (FO) evaluates the complete target set using
the final model after the stream.
PU measures performance along the online trajectory, while FO measures the
model retained after adaptation.

\noindent\textbf{Architectures and budgets.}
For ResNet-50~\citep{he2016deep} on Office-31 and ResNet-101 on VisDA-C,
we apply SDL either to the 256-dimensional bottleneck FC layer or to
output-channel groups in the final residual stage.
For DeiT-S/16~\citep{touvron2021training}, we apply SDL to the QK, VO, and
FFN groups in the last three Transformer blocks.
These settings cover three adaptation granularities:
element-wise FC parameters, convolutional output-channel groups, and
structured Transformer groups.
All three use the same group-budget ratios
$\rho\in\{0.0005,0.001,0.002\}$.

\noindent\textbf{Compared methods.}
We instantiate SDL with two adaptation objectives,
SHOT~\citep{liang2020we} and COME~\citep{zhang2025come}.
For each objective and architecture, we include three reference models:
Source-only, Full-dense, and Candidate-dense.
Full-dense updates all parameters except the classifier head, whereas
Candidate-dense updates all parameters in the candidate space used by SDL.
We further compare SDL with three sparse selectors under the same group
budget.
Random selects groups uniformly at random.
Magnitude ranks groups by source-weight magnitude.
Saliency ranks groups by the current weight--gradient saliency score.
These comparisons isolate the effect of learning the adaptation support under
a fixed budget.
We also report Tent~\citep{wang2020tent},
EATA~\citep{niu2022efficient}, and
NCTTA~\citep{chen2026neural} as standalone OTTA references.

\textbf{Controlled comparison design.}
The dense and sparse controls separate several sources of improvement.
Candidate-dense tests whether restricting adaptation to the SDL candidate
space is sufficient without support selection.
Random, Magnitude, and Saliency additionally hold both the candidate space
and group budget fixed, so their comparison with SDL directly tests how the
support is chosen under the same structural budget.
Full-dense provides a reference for adaptation without the candidate-space
sparsity constraint.

\noindent\textbf{Experimental configurations.}
For each objective, architecture, and budget, we use a fixed SDL
configuration throughout evaluation.
On Office-31, the same configuration is shared across all six directed
transfers for a given objective, architecture, and budget.
All methods use the same source model, target stream, and preprocessing.
Candidate-dense and the sparse selectors use the same candidate space as SDL,
while each baseline retains its prescribed optimizer and method-specific
adaptation settings.
Appendix~\ref{sec:appendix_experimental_details} provides the complete
experimental protocol and hyperparameter settings.

\subsection{Main Results}
\label{sec:main_results}

We focus the main comparison on DeiT-S/16 at $\rho=0.001$, corresponding
to at most $K=6$ active groups.
The same architecture and support budget are used on Office-31 and VisDA-C.
Complete results across architectures and budgets are reported in
Appendices~\ref{sec:appendix_office_results} and
\ref{sec:appendix_visda_results}.

\begin{table}[t]
  \centering
  \small
  \scriptsize
  \caption{Office-31 accuracy (\%) for DeiT-S/16 at $\rho=0.001$ ($K=6$). Bold values are best among Random, Magnitude, Saliency, and SDL within each objective; dark cells are best over the complete column. SDL rows are shaded.}
  \label{tab:office_transformer_main}
  \setlength{\tabcolsep}{1.3pt}
  \renewcommand{\arraystretch}{0.82}
  \resizebox{\textwidth}{!}{%
  \begin{tabular}{ll*{7}{r}!{\color{gray}\vrule}*{7}{r}}
    \toprule
    Objective & Variant & \multicolumn{7}{c!{\color{gray}\vrule}}{PU} & \multicolumn{7}{c}{FO} \\
    \cmidrule(lr){3-9}\cmidrule(lr){10-16}
    & & A$\to$D & A$\to$W & D$\to$A & D$\to$W & W$\to$A & W$\to$D & Avg. & A$\to$D & A$\to$W & D$\to$A & D$\to$W & W$\to$A & W$\to$D & Avg. \\
    \midrule
    \multicolumn{16}{l}{\textit{Controlled adaptation}} \\
    -- & Source-only & 82.73 & 79.25 & 63.51 & 94.21 & 66.06 & 99.60 & 80.89 & 82.13 & 79.37 & 64.29 & 94.09 & 66.21 & 99.60 & 80.95 \\
    \addlinespace[1pt]
    SHOT & Full-dense & \gb{84.34} & \gb{83.40} & 63.65 & \gb{94.84} & \gb{67.94} & \gb{99.80} & \gb{82.33} & \gb{85.74} & \gb{85.66} & 63.51 & \gb{95.60} & \gb{68.23} & 99.80 & \gb{83.09} \\
    SHOT & Candidate-dense & 83.13 & 80.38 & \gb{64.00} & 94.21 & 66.74 & 99.60 & 81.34 & 83.94 & 81.13 & \gb{65.35} & 94.21 & 67.38 & \gb{100.00} & 82.00 \\
    SHOT & Random & 82.73 & 79.25 & 63.52 & \best{94.21} & 66.06 & \best{99.60} & 80.90 & 82.13 & 79.37 & \best{64.30} & \best{94.09} & 66.23 & 99.60 & 80.95 \\
    SHOT & Magnitude & 82.73 & 79.25 & 63.51 & \best{94.21} & 66.06 & \best{99.60} & 80.89 & 82.13 & 79.37 & 64.29 & \best{94.09} & 66.21 & 99.60 & 80.95 \\
    SHOT & Saliency & 82.73 & 79.25 & 63.54 & \best{94.21} & 66.10 & \best{99.60} & 80.91 & 82.13 & 79.37 & 64.29 & \best{94.09} & 66.24 & 99.60 & 80.95 \\
    \rowcolor{gray!15}
    SHOT & \textbf{SDL} & \best{83.33} & \best{79.75} & \best{63.79} & 93.84 & \best{66.28} & \best{99.60} & \best{81.10} & \best{83.94} & \best{80.13} & 64.04 & 93.96 & \best{66.84} & \best{99.80} & \best{81.45} \\
    \addlinespace[1pt]
    COME & Full-dense & 82.73 & 79.50 & 63.54 & 94.21 & 65.99 & 99.60 & 80.93 & 82.53 & 79.50 & 64.50 & 94.09 & 66.42 & 99.60 & 81.11 \\
    COME & Candidate-dense & 82.73 & 79.25 & 63.54 & 94.21 & 66.06 & 99.60 & 80.90 & 82.13 & 79.37 & 64.29 & 94.09 & 66.31 & 99.60 & 80.96 \\
    COME & Random & \best{82.73} & \best{79.25} & 63.51 & \best{94.21} & \best{66.06} & \best{99.60} & 80.89 & \best{82.13} & \best{79.37} & \best{64.29} & \best{94.09} & 66.21 & \best{99.60} & \best{80.95} \\
    COME & Magnitude & \best{82.73} & \best{79.25} & 63.51 & \best{94.21} & \best{66.06} & \best{99.60} & 80.89 & \best{82.13} & \best{79.37} & \best{64.29} & \best{94.09} & 66.21 & \best{99.60} & \best{80.95} \\
    COME & Saliency & \best{82.73} & \best{79.25} & 63.51 & \best{94.21} & \best{66.06} & \best{99.60} & 80.89 & \best{82.13} & \best{79.37} & \best{64.29} & \best{94.09} & 66.21 & \best{99.60} & \best{80.95} \\
    \rowcolor{gray!15}
    COME & \textbf{SDL} & \best{82.73} & \best{79.25} & \best{63.58} & \best{94.21} & 66.03 & \best{99.60} & \best{80.90} & \best{82.13} & \best{79.37} & 64.25 & \best{94.09} & \best{66.28} & \best{99.60} & \best{80.95} \\
    \midrule
    \multicolumn{16}{l}{\textit{Standard OTTA references}} \\
    Tent & DeiT full & 83.13 & 81.26 & 57.88 & 94.59 & 65.55 & \gb{99.80} & 80.37 & 83.73 & 82.26 & 51.08 & 94.72 & 63.40 & 99.80 & 79.17 \\
    Tent & Transformer & 83.13 & 79.62 & 62.18 & 94.09 & 65.31 & 99.60 & 80.65 & 82.73 & 79.62 & 61.66 & 93.84 & 64.89 & \gb{100.00} & 80.46 \\
    \addlinespace[1pt]
    EATA & DeiT full & 82.93 & 79.25 & 63.60 & 94.21 & 66.09 & 99.60 & 80.95 & 83.13 & 79.37 & 64.32 & 94.09 & 66.35 & 99.60 & 81.14 \\
    EATA & Transformer & 82.73 & 79.25 & 63.53 & 94.21 & 66.12 & 99.60 & 80.91 & 82.13 & 79.37 & 64.29 & 94.09 & 66.24 & 99.60 & 80.95 \\
    \addlinespace[1pt]
    NCTTA & DeiT full & 83.53 & 79.37 & 63.64 & 94.09 & 65.09 & 99.60 & 80.89 & 83.33 & 80.88 & 62.62 & 94.47 & 64.22 & \gb{100.00} & 80.92 \\
    NCTTA & Transformer & 83.13 & 79.50 & 63.53 & 93.96 & 65.34 & 99.60 & 80.84 & 82.53 & 80.25 & 64.04 & 94.09 & 65.39 & 99.60 & 80.98 \\
    \bottomrule
  \end{tabular}}
\end{table}

\noindent\textbf{Office-31: Learned support improves persistent adaptation under SHOT.}
As shown in Table~\ref{tab:office_transformer_main}, the fixed sparse
selectors under SHOT remain close to Source-only, whereas SDL consistently
improves under the same six-group budget.
The advantage is modest in PU but becomes larger in FO: SDL exceeds the
strongest sparse selector by $0.19$ and $0.50$ percentage points,
respectively.
Since FO evaluates the final model after the complete target stream, the
larger FO separation is consistent with the discovered support remaining
useful after repeated online write-back rather than benefiting only the
current batch.

This pattern is also visible across individual transfers.
SDL improves four of the six domain pairs under both PU and FO, indicating
that the average gain is not driven by one favorable transfer.
However, Candidate-dense and Full-dense remain stronger on average.
Office-31 therefore represents a relatively mild setting: learning where to
adapt improves over fixed sparse selection, but a six-group support does not
capture all useful SHOT adaptation available to the dense models.

COME provides a useful contrast in the same table.
Candidate-dense and all sparse variants remain almost unchanged from
Source-only, and changing the selector produces essentially no separation.
This suggests that support selection is not the main bottleneck in this
regime.
When adaptation within the candidate space itself produces little effective
change, identifying a different sparse subset cannot yield a substantial
improvement.

\noindent\textbf{VisDA-C: Support selection becomes critical under SHOT.}
Table~\ref{tab:visda_transformer_main} shows a much stronger separation on
VisDA-C.
The ordering of the controlled variants is particularly informative:
the fixed sparse selectors remain near Source-only, Candidate-dense provides
a clear improvement, and SDL closes most of the remaining gap to Full-dense.
Thus, sparsity alone is not sufficient, but simply updating the entire
candidate space is not sufficient either.
The key difference is which structured groups are selected for adaptation.

Under SHOT, SDL exceeds the strongest budget-matched sparse selector by
$14.29$ points in FO mAcc and Candidate-dense by $8.56$ points, while
remaining only $1.08$ points below Full-dense.
The gap between SDL and the fixed sparse selectors is also substantially
larger in FO than in PU.
As on Office-31, this indicates that the benefit of the learned support is
not limited to immediate post-update predictions and becomes more pronounced
in the model retained after the online stream.

The class-wise results in
Table~\ref{tab:visda_transformer_main} show that the aggregate improvement is
broad rather than driven by a single category.
SDL improves 10 of the 12 classes over the strongest fixed sparse selector
under both PU and FO, with large gains on several initially difficult
categories.
The exceptions are Car and Person, where performance drops sharply.
The learned support therefore changes how the limited adaptation capacity is
distributed across classes: substantial gains on most categories coexist
with clear trade-offs on a smaller subset.

COME again shows little separation among candidate-space variants.
Candidate-dense remains close to Source-only, and SDL is essentially tied
with the fixed sparse selectors.
Taken together with Office-31, the two objectives reveal a consistent
interaction: support discovery is most useful when the base adaptation
objective provides informative update directions within the candidate space.
SDL can then concentrate those directions into a small support, but support
selection alone cannot compensate for an ineffective update signal.

At this operating point, SDL activates at most 4,608 scalars, corresponding
to only $0.0213\%$ of DeiT-S/16.
Complete parameter footprints and runtime measurements are reported in
Appendix~\ref{sec:appendix_efficiency}.

\begin{table}[t]
  \centering
  \scriptsize
  \caption{VisDA-C class accuracy (\%) for DeiT-S/16 at $\rho=0.001$ ($K=6$). PU and FO are reported side by side. Bold values are best among Random, Magnitude, Saliency, and SDL within each objective; dark cells are best over the complete column. SDL rows are shaded.}
  \label{tab:visda_transformer_main}
  \setlength{\tabcolsep}{0.55pt}
  \renewcommand{\arraystretch}{0.82}
  \resizebox{\textwidth}{!}{%
  \begin{tabular}{ll*{13}{r}!{\color{gray}\vrule}*{13}{r}}
    \toprule
    Objective & Variant & \multicolumn{13}{c!{\color{gray}\vrule}}{PU} & \multicolumn{13}{c}{FO} \\
    \cmidrule(lr){3-15}\cmidrule(lr){16-28}
    & & Aero. & Bike & Bus & Car & Horse & Knife & Moto. & Person & Plant & Skate & Train & Truck & mAcc & Aero. & Bike & Bus & Car & Horse & Knife & Moto. & Person & Plant & Skate & Train & Truck & mAcc \\
    \midrule
    \multicolumn{28}{l}{\textit{Controlled adaptation}} \\
    -- & Source-only & 75.86 & 8.81 & 29.25 & 74.90 & 60.29 & 24.00 & 66.20 & 16.27 & 73.95 & 40.90 & 82.60 & 10.85 & 46.99 & 75.64 & 9.12 & 29.42 & 74.84 & 59.99 & 26.31 & 66.30 & 16.02 & 73.82 & 40.64 & 82.67 & 10.71 & 47.12 \\
    \addlinespace[1pt]
    SHOT & Full-dense & 79.98 & \gb{43.02} & \gb{62.17} & 40.24 & 66.42 & \gb{51.13} & 66.99 & \gb{23.15} & 80.37 & \gb{55.55} & 78.21 & \gb{35.04} & \gb{56.86} & 80.94 & \gb{71.77} & \gb{71.28} & 36.33 & 75.14 & 75.86 & 59.54 & \gb{43.62} & 76.52 & 46.34 & 76.94 & \gb{36.73} & \gb{62.58} \\
    SHOT & Candidate-dense & 81.65 & 9.24 & 49.47 & 60.34 & 64.93 & 20.24 & 69.69 & 15.93 & 77.14 & 48.01 & \gb{85.25} & 22.39 & 50.35 & \gb{84.48} & 10.39 & 62.62 & 50.51 & 70.58 & 18.51 & \gb{70.86} & 17.43 & 79.07 & \gb{56.73} & 85.27 & 28.88 & 52.94 \\
    SHOT & Random & 75.84 & 8.81 & 29.27 & 74.86 & 60.29 & 23.98 & 66.23 & \best{16.28} & 73.96 & 40.89 & 82.61 & 10.87 & 46.99 & 75.67 & 9.13 & 29.44 & 74.81 & 60.01 & 26.31 & 66.35 & \best{16.05} & 73.83 & 40.64 & 82.69 & 10.81 & 47.15 \\
    SHOT & Magnitude & 75.84 & 8.81 & 29.25 & 74.91 & 60.29 & 24.00 & 66.22 & 16.27 & 73.93 & 40.86 & 82.60 & 10.85 & 46.98 & 75.64 & 9.12 & 29.42 & 74.87 & 59.97 & 26.31 & 66.30 & 16.02 & 73.82 & 40.64 & 82.67 & 10.71 & 47.13 \\
    SHOT & Saliency & 76.03 & 8.78 & 29.36 & \best{75.02} & 60.24 & 24.05 & 66.44 & 15.97 & 73.97 & 40.95 & 82.29 & 10.87 & 47.00 & 76.08 & 9.06 & 29.89 & \best{75.08} & 59.94 & 26.31 & 66.86 & 15.75 & 73.80 & 40.46 & 82.32 & 11.01 & 47.21 \\
    \rowcolor{gray!15}
    SHOT & \textbf{SDL} & \sgb{83.60} & \best{34.47} & \best{61.83} & 45.07 & \sgb{86.57} & \best{29.30} & \sgb{69.88} & 1.77 & \sgb{81.29} & \best{54.23} & \best{84.56} & \best{29.60} & \best{55.18} & \best{79.46} & \best{69.38} & \best{68.91} & 40.30 & \sgb{89.58} & \sgb{79.23} & \best{69.63} & 0.23 & \sgb{81.47} & \best{42.83} & \sgb{85.65} & \best{31.31} & \best{61.50} \\
    \addlinespace[1pt]
    COME & Full-dense & 77.56 & 8.29 & 23.60 & 80.49 & 59.22 & 21.98 & 65.94 & 14.60 & 75.62 & 38.76 & 78.28 & 8.35 & 46.06 & 78.61 & 7.57 & 17.53 & 85.87 & 58.17 & 21.16 & 65.77 & 12.65 & 77.18 & 35.73 & 72.99 & 6.40 & 44.97 \\
    COME & Candidate-dense & 76.17 & 8.84 & 28.29 & 75.78 & 60.31 & 23.95 & 66.01 & 16.12 & 74.24 & 40.55 & 82.22 & 10.31 & 46.90 & 76.00 & 9.09 & 28.04 & 76.48 & 60.16 & 26.31 & 65.96 & 15.93 & 74.32 & 39.98 & 82.08 & 9.68 & 47.00 \\
    COME & Random & 75.85 & \best{8.81} & 29.21 & 74.91 & \best{60.29} & 23.98 & 66.22 & \best{16.30} & 73.95 & 40.89 & \best{82.60} & 10.83 & 46.99 & \best{75.67} & \best{9.13} & \best{29.42} & 74.86 & \best{60.02} & \best{26.31} & 66.33 & \best{16.03} & \best{73.84} & \best{40.64} & 82.67 & 10.67 & \best{47.13} \\
    COME & Magnitude & 75.84 & \best{8.81} & \best{29.23} & 74.92 & \best{60.29} & \best{24.05} & 66.20 & \best{16.30} & \best{73.97} & \best{40.90} & \best{82.60} & \best{10.85} & \best{47.00} & \best{75.67} & 9.12 & \best{29.42} & 74.87 & 59.99 & \best{26.31} & 66.30 & 16.00 & \best{73.84} & \best{40.64} & \best{82.70} & \best{10.71} & \best{47.13} \\
    COME & Saliency & \best{75.86} & \best{8.81} & 29.19 & 74.92 & \best{60.29} & \best{24.05} & 66.23 & 16.27 & 73.95 & \best{40.90} & \best{82.60} & \best{10.85} & 46.99 & \best{75.67} & 9.12 & 29.38 & 74.90 & 59.97 & \best{26.31} & 66.32 & 16.02 & 73.82 & 40.60 & 82.65 & 10.69 & 47.12 \\
    \rowcolor{gray!15}
    COME & \textbf{SDL} & \best{75.86} & \best{8.81} & 29.19 & \best{74.94} & \best{60.29} & \best{24.05} & \best{66.25} & 16.28 & 73.95 & \best{40.90} & \best{82.60} & 10.83 & \best{47.00} & \best{75.67} & 9.12 & 29.36 & \best{74.94} & 59.97 & \best{26.31} & \best{66.39} & \best{16.03} & 73.80 & 40.60 & 82.63 & 10.67 & 47.12 \\
    \midrule
    \multicolumn{28}{l}{\textit{Standard OTTA references}} \\
    Tent & DeiT full & 28.39 & 1.29 & 2.64 & \gb{98.26} & 10.34 & 2.31 & 10.66 & 1.07 & 12.84 & 6.09 & 9.82 & 0.78 & 15.38 & 0.55 & 0.00 & 0.00 & \gb{100.00} & 0.00 & 0.00 & 0.00 & 0.00 & 0.00 & 0.04 & 0.00 & 0.00 & 8.38 \\
    Tent & Transformer & 55.32 & 4.72 & 8.68 & 95.26 & 29.70 & 9.20 & 39.49 & 3.12 & 45.42 & 14.86 & 45.87 & 2.81 & 29.54 & 22.46 & 0.83 & 0.51 & 99.97 & 4.22 & 1.69 & 16.70 & 0.00 & 7.80 & 0.88 & 9.66 & 0.32 & 13.75 \\
    \addlinespace[1pt]
    EATA & DeiT full & 75.86 & 8.81 & 29.23 & 74.90 & 60.29 & 24.05 & 66.24 & 16.28 & 73.99 & 40.86 & 82.60 & 10.87 & 47.00 & 75.67 & 9.12 & 29.42 & 74.86 & 60.01 & 26.31 & 66.32 & 16.02 & 73.82 & 40.64 & 82.65 & 10.72 & 47.13 \\
    EATA & Transformer & 75.86 & 8.81 & 29.25 & 74.90 & 60.29 & 24.05 & 66.22 & 16.28 & 73.95 & 40.90 & 82.60 & 10.85 & 47.00 & 75.64 & 9.12 & 29.42 & 74.84 & 59.99 & 26.31 & 66.30 & 16.02 & 73.84 & 40.64 & 82.65 & 10.71 & 47.12 \\
    \addlinespace[1pt]
    NCTTA & DeiT full & 49.34 & 2.96 & 7.16 & 95.99 & 24.13 & 7.18 & 25.97 & 2.93 & 28.75 & 14.16 & 23.44 & 1.98 & 23.67 & 20.57 & 0.03 & 0.09 & 99.98 & 1.45 & 0.34 & 1.26 & 0.00 & 0.75 & 0.66 & 0.02 & 0.00 & 10.43 \\
    NCTTA & Transformer & 74.03 & 8.00 & 21.41 & 85.34 & 53.51 & 19.95 & 59.02 & 10.38 & 70.70 & 34.11 & 74.88 & 8.35 & 43.31 & 70.38 & 6.79 & 12.43 & 94.89 & 42.38 & 14.41 & 50.50 & 3.65 & 62.72 & 25.16 & 64.97 & 5.12 & 37.78 \\
    \bottomrule
  \end{tabular}}
\end{table}

\subsection{Hyperparameter Sensitivity}
\label{subsec:hparam_sensitivity}

We study hyperparameter sensitivity using SHOT on Office-31 with FC
parameters at $\rho=0.001$.
Each sweep varies one hyperparameter while keeping the remaining settings
fixed.
Table~\ref{tab:sdl_hparam_sensitivity} reports FO accuracy together with the
maximum Stage-1 discovery length across the six transfers.

\noindent\textbf{Discovery dynamics.}
Table~\ref{tab:sdl_hparam_sensitivity} reveals a clear relationship between
how the sparse path is traversed and the quality of the resulting support.
Increasing $\alpha$ from $0.10$ to $0.20$ roughly halves the maximum
discovery length, but reduces FO by more than two points.
A larger step therefore accelerates traversal at the cost of a coarser path,
which can miss useful intermediate supports.

The effects of $\kappa$ and $\nu$ show that longer discovery is not
necessarily more effective.
Increasing $\kappa$ from $1.0$ to $1.5$ leaves FO almost unchanged while
requiring more iterations, whereas $\kappa=2.0$ reaches the iteration limit
and performs worse.
For $\nu$, the tighter-coupling setting achieves both the highest FO and a
shorter discovery path, while $\nu=1.0$ reaches the iteration limit.
These results favor a regime in which structural support responds sufficiently
quickly to the functional update without making the path excessively coarse
or difficult to resolve.

\noindent\textbf{Persistent write-back.}
The write-back coefficient exhibits a different trade-off.
Increasing $\omega$ from $0.05$ to $0.30$ improves FO from $78.36\%$ to
$80.19\%$, showing that retaining more of each sparse update can improve the
final adapted model.
At the same time, the maximum discovery length increases from 1,383 to 1,962
iterations.
A stronger write-back changes the starting model seen by subsequent batches
more substantially, which can make later support discovery more demanding.

Overall, the sensitivity results suggest that SDL does not rely on making
the discovery dynamics as aggressive as possible.
Good performance is obtained when the sparse path is resolved at a moderate
scale, while $\omega$ separately controls how strongly each discovered update
is accumulated over the target stream.

\begin{table}[t]
    \centering
    \scriptsize
    \caption{Controlled SDL sensitivity on Office-31 with SHOT, FC parameters,
    and $\rho=0.001$. Each block varies one quantity and fixes the values shown
    in the third column. S1 max is the maximum number of Stage-1 iterations.
    Bold marks the best FO value within each block.}
    \label{tab:sdl_hparam_sensitivity}
    \setlength{\tabcolsep}{4.0pt}
    \renewcommand{\arraystretch}{0.92}
    \begin{tabular}{lclrr}
        \toprule
        \textbf{Varied} & \textbf{Value} & \textbf{Fixed quantities} &
        \textbf{FO} & \textbf{S1 max} \\
        \midrule
        $\alpha$ & .10 & $\kappa=1,\nu=.50,\omega=.20$ & \textbf{79.559} & 2268 \\
                  & .15 &                                        & 78.518 & 1379 \\
                  & .20 &                                        & 77.208 & 1121 \\
        \midrule
        $\kappa$ & 1.0 & $\alpha=.10,\nu=.50,\omega=.20$ & \textbf{79.559} & 2268 \\
                  & 1.5 &                                        & 79.537 & 2501 \\
                  & 2.0 &                                        & 77.924 & 3000 \\
        \midrule
        $\nu$ & .25 & $\alpha=.10,\kappa=1,\omega=.20$ & \textbf{80.099} & 1623 \\
               & .50 &                                      & 79.559 & 2268 \\
               & 1.0 &                                      & 78.968 & 3000 \\
        \midrule
        $\omega$ & .05 & $\alpha=.10,\kappa=1,\nu=.25$ & 78.361 & 1383 \\
                  & .20 &                                     & 80.099 & 1623 \\
                  & .30 &                                     & \textbf{80.194} & 1962 \\
        \bottomrule
    \end{tabular}
\end{table}

\section{Conclusions}

This work reframes online test-time adaptation as a problem of learning not
only \emph{how} to update a model, but also \emph{where} those updates should
occur.
Sparse Delta Learning (SDL) realizes this view by discovering a structured
support for each target batch under an explicit group budget, then applying
the original TTA optimizer only within that support.
The same formulation extends across fully connected, convolutional, and
Transformer parameters through architecture-specific group definitions.
Across Office-31 and VisDA-C, our results show that sparsity alone is not
sufficient: when the base adaptation objective provides useful update
directions, learning where to place a limited update budget can substantially
outperform fixed sparse selection and approach dense adaptation with a very
small parameter footprint.

The controlled comparisons further reveal an interaction between the
adaptation objective and the learned support.
When the base objective provides informative directions, support learning can
concentrate a limited update budget on a much more effective parameter
subspace than fixed sparse selection.
When the objective produces little effective change in the candidate space,
as observed for COME in the Transformer setting, changing the support alone
provides little benefit.
These results suggest that the adaptation signal and its parameter support
should be treated as complementary design axes in OTTA:
the former determines \emph{what} change is useful, while the latter
determines \emph{where} that change is allowed to act.

A remaining systems challenge is the cost of support discovery, since the
current inverse-scale-space search dominates online latency.
Developing faster approximations to the discovery path while preserving the
quality of the selected support is therefore an important direction toward
practical deployment-time support learning.

\subsection*{AI Use Statement}

We used generative AI tools only for language polishing and editing during
the preparation of early manuscript drafts.
All research ideas, methodologies, implementations, experiments, analyses,
and conclusions were developed and verified by the authors.
The authors reviewed all AI-assisted edits and take full responsibility for
the final manuscript and its claims.

\subsection*{Reproducibility Statement}

We will release the code used in this work to support reproducibility of the
reported experiments and results.
Detailed experimental settings and implementation details are provided in
the main paper and appendix.

\bibliography{references}

\begin{thebibliography}{20}
\providecommand{\natexlab}[1]{#1}
\providecommand{\url}[1]{\texttt{#1}}
\expandafter\ifx\csname urlstyle\endcsname\relax
  \providecommand{\doi}[1]{doi: #1}\else
  \providecommand{\doi}{doi: \begingroup \urlstyle{rm}\Url}\fi

\bibitem[Aljalbout et~al.(2026)Aljalbout, Xing, Romero, Akinola, Garrett,
  Heiden, Gupta, Hermans, Narang, Fox, Scaramuzza, and
  Ramos]{aljalbout2026reality}
Elie Aljalbout, Jiaxu Xing, Angel Romero, Iretiayo Akinola, Caelan~Reed
  Garrett, Eric Heiden, Abhishek Gupta, Tucker Hermans, Yashraj Narang, Dieter
  Fox, Davide Scaramuzza, and Fabio Ramos.
\newblock The reality gap in robotics: Challenges, solutions, and best
  practices.
\newblock \emph{Annual Review of Control, Robotics, and Autonomous Systems},
  9:\penalty0 403--432, 2026.

\bibitem[Burger et~al.(2006)Burger, Gilboa, Osher, and Xu]{burger2006nonlinear}
Martin Burger, Guy Gilboa, Stanley Osher, and Jinjun Xu.
\newblock Nonlinear inverse scale space methods.
\newblock \emph{Communications in Mathematical Sciences}, 4\penalty0
  (1):\penalty0 179--212, 2006.

\bibitem[Chen et~al.(2026)Chen, Du, Huang, Jiang, Lu, Jiang, and
  Wang]{chen2026neural}
Xiao Chen, Zhongjing Du, Jiazhen Huang, Xu~Jiang, Li~Lu, Jingyan Jiang, and Zhi
  Wang.
\newblock Neural collapse in test-time adaptation.
\newblock In \emph{Proceedings of the IEEE/CVF Conference on Computer Vision
  and Pattern Recognition}, pp.\  10567--10576, 2026.

\bibitem[Ding et~al.(2025)Ding, Fan, Wang, Sun, and Fu]{ding2025adaptive}
Yizhuo Ding, Ke~Fan, Yikai Wang, Xinwei Sun, and Yanwei Fu.
\newblock Adaptive pruning of pretrained transformer via differential
  inclusions.
\newblock In \emph{International Conference on Learning Representations}, 2025.

\bibitem[Fu et~al.(2020)Fu, Liu, Li, Sun, Zeng, and Yao]{fu2020dessilbi}
Yanwei Fu, Chen Liu, Donghao Li, Xinwei Sun, Jinshan Zeng, and Yuan Yao.
\newblock {DessiLBI}: Exploring structural sparsity of deep networks via
  differential inclusion paths.
\newblock In \emph{International Conference on Machine Learning}, volume 119 of
  \emph{Proceedings of Machine Learning Research}, pp.\  3315--3326, 2020.

\bibitem[He et~al.(2016)He, Zhang, Ren, and Sun]{he2016deep}
Kaiming He, Xiangyu Zhang, Shaoqing Ren, and Jian Sun.
\newblock Deep residual learning for image recognition.
\newblock In \emph{Proceedings of the IEEE Conference on Computer Vision and
  Pattern Recognition}, pp.\  770--778, 2016.

\bibitem[Huang et~al.(2016)Huang, Sun, Xiong, and Yao]{huang2016split}
Chendi Huang, Xinwei Sun, Jiechao Xiong, and Yuan Yao.
\newblock Split {LBI}: An iterative regularization path with structural
  sparsity.
\newblock In \emph{Advances in Neural Information Processing Systems},
  volume~29, pp.\  3369--3377, 2016.

\bibitem[Kim et~al.(2026)Kim, Han, and Hwang]{kim2026buffer}
Hyeongyu Kim, GeonHui Han, and Dosik Hwang.
\newblock Buffer layers for test-time adaptation.
\newblock In \emph{Advances in Neural Information Processing Systems},
  volume~38, pp.\  141127--141149, 2026.

\bibitem[Liang et~al.(2020)Liang, Hu, and Feng]{liang2020we}
Jian Liang, Dapeng Hu, and Jiashi Feng.
\newblock Do we really need to access the source data? {S}ource hypothesis
  transfer for unsupervised domain adaptation.
\newblock In \emph{International Conference on Machine Learning}, pp.\
  6028--6039. PMLR, 2020.

\bibitem[Liang et~al.(2025)Liang, He, and Tan]{liang2025comprehensive}
Jian Liang, Ran He, and Tieniu Tan.
\newblock A comprehensive survey on test-time adaptation under distribution
  shifts.
\newblock \emph{International Journal of Computer Vision}, 133\penalty0
  (1):\penalty0 31--64, 2025.

\bibitem[Niu et~al.(2022)Niu, Wu, Zhang, Chen, Zheng, Zhao, and
  Tan]{niu2022efficient}
Shuaicheng Niu, Jiaxiang Wu, Yifan Zhang, Yaofo Chen, Shijian Zheng, Peilin
  Zhao, and Mingkui Tan.
\newblock Efficient test-time model adaptation without forgetting.
\newblock In \emph{International Conference on Machine Learning}, pp.\
  16888--16905. PMLR, 2022.

\bibitem[Osher et~al.(2005)Osher, Burger, Goldfarb, Xu, and
  Yin]{osher2005iterative}
Stanley Osher, Martin Burger, Donald Goldfarb, Jinjun Xu, and Wotao Yin.
\newblock An iterative regularization method for total variation-based image
  restoration.
\newblock \emph{Multiscale Modeling \& Simulation}, 4\penalty0 (2):\penalty0
  460--489, 2005.

\bibitem[Osher et~al.(2016)Osher, Ruan, Xiong, Yao, and Yin]{osher2016sparse}
Stanley Osher, Feng Ruan, Jiechao Xiong, Yuan Yao, and Wotao Yin.
\newblock Sparse recovery via differential inclusions.
\newblock \emph{Applied and Computational Harmonic Analysis}, 41\penalty0
  (2):\penalty0 436--469, 2016.

\bibitem[Peng et~al.(2017)Peng, Usman, Kaushik, Hoffman, Wang, and
  Saenko]{peng2017visda}
Xingchao Peng, Ben Usman, Neela Kaushik, Judy Hoffman, Dequan Wang, and Kate
  Saenko.
\newblock {VisDA}: The visual domain adaptation challenge.
\newblock \emph{arXiv preprint arXiv:1710.06924}, 2017.

\bibitem[Saenko et~al.(2010)Saenko, Kulis, Fritz, and
  Darrell]{saenko2010adapting}
Kate Saenko, Brian Kulis, Mario Fritz, and Trevor Darrell.
\newblock Adapting visual category models to new domains.
\newblock In \emph{European Conference on Computer Vision}, pp.\  213--226.
  Springer, 2010.

\bibitem[Tian \& Lyu(2024)Tian and Lyu]{tian2024parameter}
Jiaxu Tian and Fan Lyu.
\newblock Parameter-selective continual test-time adaptation.
\newblock In \emph{Asian Conference on Computer Vision}, pp.\  315--331.
  Springer, 2024.

\bibitem[Touvron et~al.(2021)Touvron, Cord, Douze, Massa, Sablayrolles, and
  J{\'e}gou]{touvron2021training}
Hugo Touvron, Matthieu Cord, Matthijs Douze, Francisco Massa, Alexandre
  Sablayrolles, and Herv{\'e} J{\'e}gou.
\newblock Training data-efficient image transformers \& distillation through
  attention.
\newblock In \emph{International Conference on Machine Learning}, pp.\
  10347--10357. PMLR, 2021.

\bibitem[Wang et~al.(2021)Wang, Shelhamer, Liu, Olshausen, and
  Darrell]{wang2020tent}
Dequan Wang, Evan Shelhamer, Shaoteng Liu, Bruno Olshausen, and Trevor Darrell.
\newblock Tent: Fully test-time adaptation by entropy minimization.
\newblock In \emph{International Conference on Learning Representations}, 2021.

\bibitem[Wang et~al.(2022)Wang, Fink, Van~Gool, and Dai]{wang2022cotta}
Qin Wang, Olga Fink, Luc Van~Gool, and Dengxin Dai.
\newblock Continual test-time domain adaptation.
\newblock In \emph{Proceedings of the IEEE/CVF Conference on Computer Vision
  and Pattern Recognition}, pp.\  7201--7211, 2022.

\bibitem[Zhang et~al.(2025)Zhang, Bian, Kong, Zhao, and Zhang]{zhang2025come}
Qingyang Zhang, Yatao Bian, Xinke Kong, Peilin Zhao, and Changqing Zhang.
\newblock {COME}: Test-time adaption by conservatively minimizing entropy.
\newblock In \emph{International Conference on Learning Representations}, 2025.

\end{thebibliography}
\bibliographystyle{iclr2027_conference}

\newpage
\appendix
\onecolumn
\raggedbottom

\section{Experimental Details}
\label{sec:appendix_experimental_details}

\subsection{Datasets and Online Evaluation}
\label{subsec:appendix_data_protocol}

Office-31 contains 2,817 Amazon images, 498 DSLR images, and 795 Webcam
images from 31 classes.
We evaluate A$\rightarrow$D, A$\rightarrow$W, D$\rightarrow$A,
D$\rightarrow$W, W$\rightarrow$A, and W$\rightarrow$D.
Accuracy is computed over samples within each transfer, and the Office-31
summary is the arithmetic mean of the six transfer accuracies.
VisDA-C uses the synthetic \texttt{train} split as source and the 55,388-image
real \texttt{validation} split as target.
Its primary metric is the arithmetic mean of the accuracies of all 12 classes;
we additionally retain sample-level overall accuracy and all class-wise
accuracies.

The target stream is a fixed random permutation generated with seed 2026.
Each stream is processed once without replay or dropped samples.
Office-31 uses a batch size of 64, and VisDA-C uses 256; both use four data
workers.
Online images are bilinearly resized to $256\times256$, randomly cropped to
$224\times224$, randomly flipped horizontally, and normalized with ImageNet
statistics.
PU is accumulated from a separate read-only forward pass after each update.
After the stream, the final model is frozen and evaluated on the full target
set using a $224\times224$ center crop to obtain FO.
The adaptation objectives use no target labels.

\subsection{Backbones, Candidate Spaces, and Budgets}
\label{subsec:appendix_candidate_spaces}

\begin{table}[H]
    \centering
    \small
    \caption{Candidate spaces used by SDL and the budget-matched sparse
    baselines. The integer budget is $K=\lfloor\rho|\mathcal G|\rfloor$ for
    $\rho\in\{0.0005,0.001,0.002\}$.}
    \label{tab:candidate_spaces}
    \setlength{\tabcolsep}{5pt}
    \begin{tabular}{>{\raggedright\arraybackslash}p{0.11\textwidth}
                    >{\raggedright\arraybackslash}p{0.36\textwidth}
                    rrp{0.16\textwidth}}
        \toprule
        \textbf{Track} & \textbf{Candidate parameters} &
        \textbf{Scalars} & \textbf{Groups} & \textbf{$K$} \\
        \midrule
        FC & ResNet bottleneck weight and bias
           & 524,544 & 524,544 & 262 / 524 / 1,049 \\
        Conv & Nine convolution weights in ResNet \texttt{layer4}
             & 12,845,056 & 9,216 & 4 / 9 / 18 \\
        Transformer & QKV, projection, and FFN weights in DeiT blocks 9--11
                    & 5,308,416 & 6,912 & 3 / 6 / 13 \\
        \bottomrule
    \end{tabular}
\end{table}

The FC track treats every scalar connection as one group and freezes its
associated bottleneck BatchNorm layer and classifier.
The Conv track groups all kernel weights that produce one output channel and
freezes BatchNorm and classifier parameters.
The Transformer track contains the 12 weight tensors
\texttt{attn.qkv}, \texttt{attn.proj}, \texttt{mlp.fc1}, and
\texttt{mlp.fc2} in blocks 9--11.
It forms 6,912 QK, VO, and FFN groups, each containing 768 scalars; all biases,
LayerNorm parameters, embeddings, earlier blocks, the final normalization
layer, and the classification head are frozen.

\subsection{Efficiency and Sparsity}
\label{sec:appendix_efficiency}

\begin{table}[H]
    \centering
    \small
    \caption{SDL scalar footprint as a percentage of all model parameters.
    FC and Transformer entries are the maximum footprints implied by $K$.
    Conv entries are the mean realized footprints in the formal SHOT runs,
    since output-channel groups contain different numbers of scalars.}
    \label{tab:sdl_param_footprint}
    \setlength{\tabcolsep}{6pt}
    \begin{tabular}{llrccc}
        \toprule
        \textbf{Dataset} & \textbf{Track} & \textbf{Model parameters} &
        $\boldsymbol{\rho=0.0005}$ & $\boldsymbol{\rho=0.001}$ &
        $\boldsymbol{\rho=0.002}$ \\
        \midrule
        Office-31 & FC                    & 24,041,086 & 0.00109\% & 0.00218\% & 0.00436\% \\
                  & Conv (realized mean)  & 24,041,086 & 0.03715\% & 0.08196\% & 0.17518\% \\
                  & Transformer           & 21,677,599 & 0.01063\% & 0.02126\% & 0.04606\% \\
        \midrule
        VisDA-C   & FC                    & 43,028,312 & 0.00061\% & 0.00122\% & 0.00244\% \\
                  & Conv (realized mean)  & 43,028,312 & 0.01841\% & 0.03986\% & 0.10282\% \\
                  & Transformer           & 21,670,284 & 0.01063\% & 0.02126\% & 0.04607\% \\
        \bottomrule
    \end{tabular}
\end{table}

For FC and Transformer, the fixed group sizes map the three integer budgets to
262/524/1,049 and 2,304/4,608/9,984 scalars, respectively.
For Conv, the formal SHOT means are 8,932/19,704/42,114 scalars on Office-31
and 7,920.7/17,153.2/44,242.0 on VisDA-C.
These measured values preserve the distinction between group sparsity and
scalar sparsity.

\paragraph{Representative parameter footprint.}
At $\rho=0.001$, SDL selects at most six groups of 768 scalars, or 4,608
scalars in total. This is 0.0213\% of DeiT-S/16 on both datasets, compared with
5,308,416 scalars in the Candidate-dense space. The two main tables therefore
hold the architecture and scalar budget fixed while changing the dataset and
adaptation objective. Table~\ref{tab:sdl_param_footprint} reports the
corresponding footprints for every architecture and budget.

\paragraph{Formal efficiency benchmark.}
We benchmark SHOT on all six Office-31 transfers with DeiT-S/16 at
$\rho=0.0005$ ($K=3$). Candidate-dense and sparse methods share the same
last-three-block candidate space; Full-dense updates the measured
all-except-classifier scope. All rows use identical target streams,
deterministic FP32 execution, batch size 64, and RTX 4090 hardware. Random is
the aggregate of three fixed masks. The formal benchmark contains 48 runs,
with one process per GPU. Runtime covers the complete online adaptation
computation after a batch is available; in particular, SDL includes Stage-1
discovery, rollback, support construction, and the masked Stage-2 update. Data
loading, read-only PU evaluation, checkpoint I/O, and final FO evaluation are
excluded.

\begin{table}[H]
  \centering
  \scriptsize
  \caption{Formal efficiency benchmark for SHOT on Office-31 with DeiT-S/16
  at $\rho=0.0005$ ($K=3$). PU and FO are averaged equally over six
  transfers, mean latency pools online batches, and peak memory is the maximum
  allocated memory over transfers and Random masks. All columns are aggregated
  from the same formal executions.}
  \label{tab:efficiency_main}
  \setlength{\tabcolsep}{3.7pt}
  \renewcommand{\arraystretch}{1.02}
  \begin{tabular}{lrrrrrr}
    \toprule
    Method & Updated scalars & Updated (\%) & PU & FO & Time (s/batch) & Peak MB \\
    \midrule
    Full-dense      & 21,665,664 & 99.94494 & 82.3282 & 83.0893 & 0.0789 & 4,119 \\
    Candidate-dense &  5,308,416 & 24.48803 & 81.3440 & 82.0019 & 0.0400 & 1,214 \\
    Random          &      2,304 &  0.01063 & 80.8932 & 80.9505 & 0.0450 & 1,219 \\
    Magnitude       &      2,304 &  0.01063 & 80.8932 & 80.9466 & 0.0426 & 1,219 \\
    Saliency        &      2,304 &  0.01063 & 80.9050 & 80.9525 & 0.0468 & 1,219 \\
    \rowcolor{gray!15}
    \textbf{SDL}    &      2,304 &  0.01063 & 81.1247 & 81.3700 & 7.0549 & 1,547 \\
    \bottomrule
  \end{tabular}
\end{table}

Table~\ref{tab:efficiency_main} shows that SDL updates 2,304 scalars per batch,
or 0.01063\% of DeiT-S/16. This reduces the update footprint by 99.957\%
relative to Candidate-dense adaptation and by 99.989\% relative to Full-dense
adaptation. Its FO accuracy is 0.42 points higher than the strongest fixed
sparse selector. This parameter efficiency does not translate into lower
latency: SDL takes 7.05 seconds per batch, 150--166$\times$ longer than the
three sparse selectors, because Stage~1 accounts for 99.22\% of its online
time. SDL uses 62.4\% less peak allocated memory than Full-dense,
but 27.0--27.5\% more than the fixed sparse and Candidate-dense variants.
Thus, the measured advantage is a smaller learned update subspace, while
support discovery remains the main systems cost.

\begin{table}[H]
  \centering
  \scriptsize
  \caption{Detailed timing and memory measurements for the formal efficiency
  benchmark. Amortized latency adds one-time mask or setup cost to the complete
  online adaptation time. Memory is reported in MiB.}
  \label{tab:efficiency_runtime_diagnostics}
  \setlength{\tabcolsep}{4.2pt}
  \begin{tabular}{lrrrrrr}
    \toprule
    Method & Mean (s) & Median (s) & P95 (s) & Amort. (s) & Peak alloc. & Peak reserv. \\
    \midrule
    Full-dense      & 0.078899 & 0.074919 & 0.079421 & 0.078912 & 4118.510 & 6192 \\
    Candidate-dense & 0.039967 & 0.035803 & 0.037841 & 0.039974 & 1213.505 & 1826 \\
    Random          & 0.045016 & 0.036608 & 0.038389 & 0.045553 & 1218.567 & 1832 \\
    Magnitude       & 0.042602 & 0.036811 & 0.055610 & 0.043701 & 1218.567 & 1832 \\
    Saliency        & 0.046827 & 0.040136 & 0.049620 & 0.046834 & 1218.594 & 1838 \\
    \rowcolor{gray!15}
    \textbf{SDL}    & 7.054882 & 6.289911 & 11.768097 & 7.054883 & 1547.435 & 2270 \\
    \bottomrule
  \end{tabular}
\end{table}

All 48 child runs pass the strict scientific checks, and all 1,040 expected
online-batch records are present. The runs share the same GPU and software
identity, target order, source checkpoint per source domain, and FP32 setting;
no resumed run, off-mask update, budget violation, or classifier update enters
the aggregate. Accuracy, updated parameters, latency, and memory in
Tables~\ref{tab:efficiency_main} and
\ref{tab:efficiency_runtime_diagnostics} are aggregated from these same
executions.

\subsection{Controlled Dense and Sparse Baselines}
\label{subsec:appendix_controlled_baselines}

\textbf{Source-only} performs inference without adaptation.
\textbf{Full-dense} updates the complete feature extractor and bottleneck for
ResNet, or every DeiT parameter except the classification head.
\textbf{Candidate-dense} updates every parameter in the candidate space of
Table~\ref{tab:candidate_spaces}.
All controlled sparse methods use the same candidate space and integer budget
as SDL.
Random uses three fixed masks with seeds 202600, 202601, and 202602, and we
report their mean.
Magnitude ranks groups once using their source-model $\ell_2$ norms.
Saliency recomputes
$\|\boldsymbol{W}_g\odot\nabla_{\boldsymbol{W}_g}\mathcal L\|_2$ on each
incoming batch and updates the global top-$K$ groups.

Within each architecture and objective, Candidate-dense, Random, Magnitude,
and Saliency use the same host optimizer.
For ResNet, SHOT and COME use SGD with momentum $0.9$, weight decay $10^{-3}$,
and Nesterov acceleration; the learning rate is $10^{-2}$ on Office-31 and
$10^{-3}$ on VisDA-C.
For DeiT-S/16, SHOT uses AdamW with learning rate $10^{-5}$, while COME uses
AdamW with learning rate $10^{-7}$; both use
$\beta=(0.9,0.999)$, $\epsilon=10^{-8}$, and weight decay $10^{-2}$.
The SHOT loss is
$0.3\mathcal L_{\mathrm{pseudo}}+\mathcal L_{\mathrm{ent}}+
\mathcal L_{\mathrm{div}}$.
COME uses entropy of opinion with $p=2$, temperature $1$, and numerical
constant $10^{-7}$.

\subsection{Standalone OTTA References}
\label{subsec:appendix_otta_references}

\begin{table}[H]
    \centering
    \small
    \caption{Optimization settings for standalone OTTA references. Each method
    performs at most one update on an incoming batch.}
    \label{tab:otta_reference_settings}
    \setlength{\tabcolsep}{5pt}
    \begin{tabular}{>{\raggedright\arraybackslash}p{0.14\textwidth}
                    >{\raggedright\arraybackslash}p{0.29\textwidth}
                    >{\raggedright\arraybackslash}p{0.47\textwidth}}
        \toprule
        \textbf{Method} & \textbf{Objective and selection} &
        \textbf{Optimizer and fixed parameters} \\
        \midrule
        Tent~\citep{wang2020tent}
        & Mean prediction entropy; no sample filtering
        & Adam, learning rate $10^{-3}$, $\beta=(0.9,0.999)$,
          $\epsilon=10^{-8}$, and zero weight decay \\
        EATA~\citep{niu2022efficient}
        & Reliable and non-redundant sample filtering with reweighted entropy
          and source Fisher regularization
        & SGD, learning rate $2.5\times10^{-4}$, momentum $0.9$, zero weight
          decay; entropy margin $0.4\ln C$, diversity margin $0.05$, and Fisher
          weight 2000 \\
        NCTTA~\citep{chen2026neural}
        & Entropy with cosine InfoNCE alignment; entropy and distance weighting
        & SGD, learning rate $10^{-3}$, momentum $0.9$, Nesterov, zero weight
          decay; entropy threshold $0.4\ln C$, top-$k=10$, and scale $5$ \\
        \bottomrule
    \end{tabular}
\end{table}

For ResNet, we evaluate normalization affine parameters in the full, FC, and
Conv scopes.
For DeiT-S/16, we evaluate all LayerNorm affine parameters and the LayerNorms
in blocks 9--11 as the full and module scopes, respectively.
The classifier and all ordinary Conv/Linear weights remain frozen in these
standalone references.

\begin{table}[H]
    \centering
    \small
    \caption{Trainable parameter footprint of the standalone OTTA references.
    Tent, EATA, and NCTTA share these scopes; percentages use the matching
    dataset-specific model, including its classification head, as denominator.}
    \label{tab:otta_reference_footprint}
    \setlength{\tabcolsep}{6pt}
    \begin{tabular}{lrrrr}
        \toprule
        & \multicolumn{2}{c}{\textbf{Office-31}} &
          \multicolumn{2}{c}{\textbf{VisDA-C}} \\
        \cmidrule(lr){2-3}\cmidrule(lr){4-5}
        \textbf{Trainable scope} & \textbf{Scalars} & \textbf{Model ratio} &
        \textbf{Scalars} & \textbf{Model ratio} \\
        \midrule
        ResNet full BatchNorm & 53,632  & 0.22308\% & 105,856 & 0.24601\% \\
        ResNet FC BatchNorm   & 512     & 0.00213\% & 512     & 0.00119\% \\
        ResNet Conv BatchNorm & 18,432  & 0.07667\% & 18,432  & 0.04284\% \\
        DeiT full LayerNorm   & 19,200  & 0.08857\% & 19,200  & 0.08860\% \\
        DeiT module LayerNorm & 4,608   & 0.02126\% & 4,608   & 0.02126\% \\
        \bottomrule
    \end{tabular}
\end{table}

\subsection{SDL Optimization and Hyperparameter Selection}
\label{subsec:appendix_sdl_selection}

Every online batch starts with fresh local
$\boldsymbol{\Delta}$, $\boldsymbol{\Gamma}$, and $\mathbf{Z}$ states.
In implementation, Stage 1 treats a group as active when $\|\boldsymbol{\Gamma}_g\|_2$ exceeds a numerical tolerance of $10^{-4}$; for Transformer groups, the norm is first divided by $\sqrt{|g|}$. Stage 1 stops when it reaches the integer budget or the limit of 3,000 iterations.
If an update crosses the budget, SDL restores the last feasible state; it does
not trim or fill the support with a top-$K$ operation.
Stage 2 starts from the persistent model plus the masked Stage-1 delta and
performs exactly one update while keeping off-support values and optimizer
states fixed.
The resulting delta is written back with coefficient $\omega$.

We fix $\kappa=1$ and select a complete $(\alpha,\nu,\omega)$ tuple for each
objective, track, and budget. Office-31 uses the equal-weight FO mean over all
six transfers, while VisDA-C uses FO on its synthetic-to-real stream. The
chosen tuple is shared across the corresponding Office-31 transfers and is
frozen before evaluation from the source checkpoint.

\noindent\textbf{Coverage of selected configurations.}
Tables~\ref{tab:shot_sdl_hparams} and~\ref{tab:come_sdl_hparams} contain one
frozen tuple for every cell in the full Cartesian product of two datasets, two
objectives, three tracks, and three budgets, for 36 configurations in total.
Each Office-31 cell uses one tuple selected from the equal-weight mean over all
six transfers and shares it across those transfers; each VisDA-C cell is
selected for its single synthetic-to-real stream.

For the FC and Conv tracks, Stage 2 uses a fresh SGD optimizer with momentum
$0.9$, weight decay $10^{-3}$, and Nesterov acceleration.
For the Transformer track, it uses a fresh AdamW optimizer with
$\beta=(0.9,0.999)$, $\epsilon=10^{-8}$, and weight decay $10^{-2}$.
The single masked update uses a fixed learning rate for each reported setting
and no learning-rate schedule. Because this is a routine optimizer setting
rather than a structure-discovery parameter, it is stated here and omitted
from Tables~\ref{tab:shot_sdl_hparams} and~\ref{tab:come_sdl_hparams}.

For $\rho=(0.0005,0.001,0.002)$, the Stage-2 learning rates for
SHOT are $(.020,.020,.005)$, $(.010,.0025,.0025)$, and
$(.005,.005,.00125)$ on Office-31 for the FC, Conv, and Transformer
tracks, respectively; the corresponding VisDA-C values are
$(.010,.0025,.005)$, $(.005,.010,.005)$, and $(.005,.010,.005)$.
For COME, the Office-31 values are
$(.0025,.0009375,.0025)$, $(.0053125,.00275,.015)$, and
$(.020,.0020,.015)$, while the VisDA-C values are
$(.005,.005,.005)$, $(.005,.005,.010)$, and
$(10^{-5},10^{-5},10^{-5})$.

\begin{table}[H]
    \centering
    \small
    \caption{Selected SDL configurations with the SHOT objective. For
    readability, $\omega$ is rounded to two significant digits.}
    \label{tab:shot_sdl_hparams}
    \setlength{\tabcolsep}{5pt}
    \begin{tabular}{llrrrrrr}
        \toprule
        \textbf{Dataset} & \textbf{Track} & $\rho$ & $K$ & $\alpha$ & $\kappa$ & $\nu$ & $\omega$ \\
        \midrule
        Office-31 & FC          & .0005 & 262  & .100 & 1 & .25 & .30    \\
                  & FC          & .0010 & 524  & .100 & 1 & .25 & .30    \\
                  & FC          & .0020 & 1049 & .150 & 1 & .50 & .30    \\
                  & Conv        & .0005 & 4    & .050 & 1 & .50 & .10    \\
                  & Conv        & .0010 & 9    & .050 & 1 & .50 & .10    \\
                  & Conv        & .0020 & 18   & .100 & 1 & 1.0 & .025   \\
                  & Transformer & .0005 & 3    & .100 & 1 & 1.0 & .10    \\
                  & Transformer & .0010 & 6    & .100 & 1 & .50 & .050   \\
                  & Transformer & .0020 & 13   & .200 & 1 & 1.0 & .025   \\
        \midrule
        VisDA-C   & FC          & .0005 & 262  & .125 & 1 & .50 & .0063  \\
                  & FC          & .0010 & 524  & .100 & 1 & .50 & .0031  \\
                  & FC          & .0020 & 1049 & .150 & 1 & .50 & .0016  \\
                  & Conv        & .0005 & 4    & .025 & 1 & .50 & .013   \\
                  & Conv        & .0010 & 9    & .025 & 1 & .50 & .025   \\
                  & Conv        & .0020 & 18   & .050 & 1 & 1.0 & .025   \\
                  & Transformer & .0005 & 3    & .200 & 1 & .50 & .20    \\
                  & Transformer & .0010 & 6    & .200 & 1 & 1.0 & .20    \\
                  & Transformer & .0020 & 13   & .200 & 1 & 1.0 & .20    \\
        \bottomrule
    \end{tabular}
\end{table}

\begin{table}[H]
    \centering
    \small
    \caption{Selected SDL configurations with the COME objective. For
    readability, $\omega$ is rounded to two significant digits.}
    \label{tab:come_sdl_hparams}
    \setlength{\tabcolsep}{5pt}
    \begin{tabular}{llrrrrrr}
        \toprule
        \textbf{Dataset} & \textbf{Track} & $\rho$ & $K$ & $\alpha$ & $\kappa$ & $\nu$ & $\omega$ \\
        \midrule
        Office-31 & FC          & .0005 & 262  & .200 & 1 & 1.0 & .0063  \\
                  & FC          & .0010 & 524  & .150 & 1 & 1.0 & .0070  \\
                  & FC          & .0020 & 1049 & .150 & 1 & 1.0 & .0094  \\
                  & Conv        & .0005 & 4    & .150 & 1 & .50 & .0032  \\
                  & Conv        & .0010 & 9    & .200 & 1 & .50 & .0033  \\
                  & Conv        & .0020 & 18   & .025 & 1 & 1.0 & .019   \\
                  & Transformer & .0005 & 3    & .150 & 1 & .50 & .010   \\
                  & Transformer & .0010 & 6    & .200 & 1 & .25 & .0018  \\
                  & Transformer & .0020 & 13   & .150 & 1 & .25 & .00050 \\
        \midrule
        VisDA-C   & FC          & .0005 & 262  & .100 & 1 & .50 & .0031  \\
                  & FC          & .0010 & 524  & .100 & 1 & .50 & .0016  \\
                  & FC          & .0020 & 1049 & .100 & 1 & .50 & .0016  \\
                  & Conv        & .0005 & 4    & .100 & 1 & .25 & .0016  \\
                  & Conv        & .0010 & 9    & .100 & 1 & .25 & .00078 \\
                  & Conv        & .0020 & 18   & .200 & 1 & .50 & .00078 \\
                  & Transformer & .0005 & 3    & .100 & 1 & 1.0 & $9.8\!\times\!10^{-5}$ \\
                  & Transformer & .0010 & 6    & .100 & 1 & 1.0 & $9.8\!\times\!10^{-5}$ \\
                  & Transformer & .0020 & 13   & .100 & 1 & 1.0 & $9.8\!\times\!10^{-5}$ \\
        \bottomrule
    \end{tabular}
\end{table}

\subsection{Implementation and Reporting}
\label{subsec:appendix_implementation}

All experiments are implemented in PyTorch and run in deterministic FP32 mode.
The classifier is frozen in every controlled comparison.
Random masks, target order, and augmentation randomness are generated from the
recorded seeds.
Accuracy runs store the resolved configuration, source-checkpoint identity,
stream identity, per-batch metrics, final summary, and class-wise VisDA-C
statistics.
Efficiency runs use one experiment process per GPU and report adaptation time
per batch, peak allocated GPU memory, Stage-1 steps, rollback frequency, and
realized support.

\section{Complete Office-31 Results}
\label{sec:appendix_office_results}
The tables below report all six transfers and their equal-weight average for every budget. Each table keeps dense controls, budget-matched sparse selectors, SDL, and architecture-matched OTTA references together.

SDL exceeds the strongest sparse selector in all 12 objective--architecture PU/FO averages at $\rho=0.0005$, in 9 of 12 at $\rho=0.001$, and in 11 of 12 at $\rho=0.002$. The largest gains occur for SHOT in the FC track and grow with the budget: PU/FO gains are 1.15/1.48 points at $\rho=0.0005$, 2.17/2.53 at $\rho=0.001$, and 2.78/3.45 at $\rho=0.002$. The increasing margin shows that SHOT can use the additional scalar support selected by SDL, whereas the fixed selectors remain close to Source-only.

The Conv and Transformer tracks show smaller but stable improvements because each selected group moves many coupled parameters. For SHOT, SDL is the best sparse variant on both PU and FO at every budget in both structured tracks. COME produces narrower margins: its FC result ranges from a 0.33-point FO gain at $\rho=0.0005$ to a 0.21-point PU loss at $\rho=0.002$, and COME--Conv loses 0.14 FO points only at $\rho=0.001$. Together with two ties at $\rho=0.001$, these cases account for the four non-wins across 36 comparisons; SDL is strictly better in the other 32.

\begin{table}[H]
  \centering
  \scriptsize
  \caption{Office-31 accuracy (\%) for the ResNet FC track at $\rho=0.0005$. Standard OTTA references use the ResNet full and FC scopes. Bold values are best among Random, Magnitude, Saliency, and SDL within each objective; dark cells are best over the complete column. SDL rows are shaded.}
  \label{tab:office_fc_b0005}
  \setlength{\tabcolsep}{1.3pt}
  \renewcommand{\arraystretch}{0.82}
  \resizebox{\textwidth}{!}{%
\begin{tabular}{ll*{7}{r}!{\color{gray}\vrule}*{7}{r}}
    \toprule
    Objective & Variant & \multicolumn{7}{c!{\color{gray}\vrule}}{PU} & \multicolumn{7}{c}{FO} \\
    \cmidrule(lr){3-9}\cmidrule(lr){10-16}
    & & A$\to$D & A$\to$W & D$\to$A & D$\to$W & W$\to$A & W$\to$D & Avg. & A$\to$D & A$\to$W & D$\to$A & D$\to$W & W$\to$A & W$\to$D & Avg. \\
    \midrule
    \multicolumn{16}{l}{\textit{Controlled adaptation}} \\
    -- & Source-only & 77.51 & 71.07 & 61.61 & 93.21 & 63.10 & 97.59 & 77.35 & 79.52 & 72.20 & 60.81 & 94.34 & 62.23 & 96.59 & 77.61 \\
    \addlinespace[1pt]
    SHOT & Full-dense & 77.11 & 76.73 & 66.58 & 95.97 & 61.72 & \gb{99.00} & 79.52 & 81.12 & \gb{84.53} & \gb{69.26} & \gb{96.86} & \gb{63.44} & \gb{99.20} & \gb{82.40} \\
    SHOT & Candidate-dense & 80.72 & 73.08 & 58.17 & 94.84 & 59.94 & 98.19 & 77.49 & 83.13 & 75.85 & 59.28 & 95.85 & 61.87 & 97.99 & 79.00 \\
    SHOT & Random & 77.51 & 71.07 & 61.62 & 93.21 & 63.12 & 97.59 & 77.35 & 79.52 & 72.20 & 60.86 & 94.34 & 62.25 & 96.59 & 77.63 \\
    SHOT & Magnitude & 77.51 & 71.07 & 61.61 & 93.21 & 63.10 & 97.59 & 77.35 & 79.52 & 72.20 & \best{60.99} & 94.34 & 62.23 & 96.59 & 77.64 \\
\bottomrule
  \end{tabular}}
\end{table}

\begin{table}[H]
  \centering
  \scriptsize
  \caption{Office-31 accuracy (\%) for the ResNet Conv track at $\rho=0.0005$. Standard OTTA references use the ResNet full and Conv scopes. Bold values are best among Random, Magnitude, Saliency, and SDL within each objective; dark cells are best over the complete column. SDL rows are shaded.}
  \label{tab:office_conv_b0005}
  \setlength{\tabcolsep}{1.3pt}
  \renewcommand{\arraystretch}{0.82}
  \resizebox{\textwidth}{!}{%
  \begin{tabular}{ll*{7}{r}!{\color{gray}\vrule}*{7}{r}}
    \toprule
    Objective & Variant & \multicolumn{7}{c!{\color{gray}\vrule}}{PU} & \multicolumn{7}{c}{FO} \\
    \cmidrule(lr){3-9}\cmidrule(lr){10-16}
    & & A$\to$D & A$\to$W & D$\to$A & D$\to$W & W$\to$A & W$\to$D & Avg. & A$\to$D & A$\to$W & D$\to$A & D$\to$W & W$\to$A & W$\to$D & Avg. \\
    \midrule
    \multicolumn{16}{l}{\textit{Controlled adaptation}} \\
    -- & Source-only & 77.51 & 71.07 & 61.61 & 93.21 & 63.10 & 97.59 & 77.35 & 79.52 & 72.20 & 60.81 & 94.34 & 62.23 & 96.59 & 77.61 \\
    \addlinespace[1pt]
    SHOT & Full-dense & 77.11 & 76.73 & 66.58 & 95.97 & 61.72 & \gb{99.00} & 79.52 & 81.12 & \gb{84.53} & \gb{69.26} & \gb{96.86} & 63.44 & \gb{99.20} & \gb{82.40} \\
    SHOT & Candidate-dense & \gb{80.12} & 72.58 & 64.70 & 94.97 & \gb{65.45} & 97.99 & 79.30 & \gb{82.73} & 75.85 & 66.92 & 95.35 & \gb{66.77} & 97.79 & 80.90 \\
    SHOT & Random & 77.51 & \best{71.11} & 61.66 & 93.21 & 63.08 & \best{97.59} & 77.36 & 79.52 & 72.24 & 60.94 & 94.34 & 62.30 & \best{96.52} & 77.64 \\
    SHOT & Magnitude & 77.71 & 70.44 & 58.34 & 93.58 & 59.84 & 97.39 & 76.22 & \best{79.92} & 72.20 & 53.14 & 94.34 & 54.31 & 95.98 & 74.98 \\
\bottomrule
  \end{tabular}}
\end{table}

\begin{table}[H]
  \centering
  \scriptsize
  \caption{Office-31 accuracy (\%) for the DeiT-S/16 Transformer track at $\rho=0.0005$. Standard OTTA references use the DeiT full and Transformer scopes. Bold values are best among Random, Magnitude, Saliency, and SDL within each objective; dark cells are best over the complete column. SDL rows are shaded.}
  \label{tab:office_transformer_b0005}
  \setlength{\tabcolsep}{1.3pt}
  \renewcommand{\arraystretch}{0.82}
  \resizebox{\textwidth}{!}{%
  \begin{tabular}{ll*{7}{r}!{\color{gray}\vrule}*{7}{r}}
    \toprule
    Objective & Variant & \multicolumn{7}{c!{\color{gray}\vrule}}{PU} & \multicolumn{7}{c}{FO} \\
    \cmidrule(lr){3-9}\cmidrule(lr){10-16}
    & & A$\to$D & A$\to$W & D$\to$A & D$\to$W & W$\to$A & W$\to$D & Avg. & A$\to$D & A$\to$W & D$\to$A & D$\to$W & W$\to$A & W$\to$D & Avg. \\
    \midrule
    \multicolumn{16}{l}{\textit{Controlled adaptation}} \\
    -- & Source-only & 82.73 & 79.25 & 63.51 & 94.21 & 66.06 & 99.60 & 80.89 & 82.13 & 79.37 & 64.29 & 94.09 & 66.21 & 99.60 & 80.95 \\
    \addlinespace[1pt]
    SHOT & Full-dense & \gb{84.34} & \gb{83.40} & 63.65 & \gb{94.84} & \gb{67.94} & \gb{99.80} & \gb{82.33} & \gb{85.74} & \gb{85.66} & 63.51 & \gb{95.60} & \gb{68.23} & 99.80 & \gb{83.09} \\
    SHOT & Candidate-dense & 83.13 & 80.38 & \gb{64.00} & 94.21 & 66.74 & 99.60 & 81.34 & 83.94 & 81.13 & \gb{65.35} & 94.21 & 67.38 & \gb{100.00} & 82.00 \\
    SHOT & Random & 82.73 & 79.25 & 63.51 & \best{94.21} & 66.06 & \best{99.60} & 80.89 & 82.13 & 79.37 & \best{64.29} & \best{94.09} & 66.23 & 99.60 & 80.95 \\
    SHOT & Magnitude & 82.73 & 79.25 & 63.51 & \best{94.21} & 66.06 & \best{99.60} & 80.89 & 82.13 & 79.37 & \best{64.29} & \best{94.09} & 66.21 & 99.60 & 80.95 \\
\bottomrule
  \end{tabular}}
\end{table}

\begin{table}[H]
  \centering
  \scriptsize
  \caption{Office-31 accuracy (\%) for the ResNet FC track at $\rho=0.001$. Standard OTTA references use the ResNet full and FC scopes. Bold values are best among Random, Magnitude, Saliency, and SDL within each objective; dark cells are best over the complete column. SDL rows are shaded.}
  \label{tab:office_fc_b001}
  \setlength{\tabcolsep}{1.3pt}
  \renewcommand{\arraystretch}{0.82}
  \resizebox{\textwidth}{!}{%
  \begin{tabular}{ll*{7}{r}!{\color{gray}\vrule}*{7}{r}}
    \toprule
    Objective & Variant & \multicolumn{7}{c!{\color{gray}\vrule}}{PU} & \multicolumn{7}{c}{FO} \\
    \cmidrule(lr){3-9}\cmidrule(lr){10-16}
    & & A$\to$D & A$\to$W & D$\to$A & D$\to$W & W$\to$A & W$\to$D & Avg. & A$\to$D & A$\to$W & D$\to$A & D$\to$W & W$\to$A & W$\to$D & Avg. \\
    \midrule
    \multicolumn{16}{l}{\textit{Controlled adaptation}} \\
    -- & Source-only & 77.51 & 71.07 & 61.61 & 93.21 & 63.10 & 97.59 & 77.35 & 79.52 & 72.20 & 60.81 & 94.34 & 62.23 & 96.59 & 77.61 \\
    \addlinespace[1pt]
    SHOT & Full-dense & 77.11 & 76.73 & 66.58 & 95.97 & 61.72 & \gb{99.00} & 79.52 & 81.12 & \gb{84.53} & \gb{69.26} & \gb{96.86} & \gb{63.44} & \gb{99.20} & \gb{82.40} \\
    SHOT & Candidate-dense & 80.72 & 73.08 & 58.17 & 94.84 & 59.94 & 98.19 & 77.49 & 83.13 & 75.85 & 59.28 & 95.85 & 61.87 & 97.99 & 79.00 \\
    SHOT & Random & 77.51 & 71.07 & 61.64 & 93.21 & \best{63.10} & 97.59 & 77.35 & 79.45 & 72.20 & 60.88 & 94.34 & 62.30 & 96.59 & 77.63 \\
    SHOT & Magnitude & 77.51 & 71.07 & \best{61.68} & 93.21 & \best{63.10} & 97.59 & 77.36 & 79.52 & 72.20 & \best{60.99} & 94.34 & 62.30 & 96.59 & 77.66 \\
\bottomrule
  \end{tabular}}
\end{table}

\begin{table}[H]
  \centering
  \scriptsize
  \caption{Office-31 accuracy (\%) for the ResNet Conv track at $\rho=0.001$. Standard OTTA references use the ResNet full and Conv scopes. Bold values are best among Random, Magnitude, Saliency, and SDL within each objective; dark cells are best over the complete column. SDL rows are shaded.}
  \label{tab:office_conv_b001}
  \setlength{\tabcolsep}{1.3pt}
  \renewcommand{\arraystretch}{0.82}
  \resizebox{\textwidth}{!}{%
  \begin{tabular}{ll*{7}{r}!{\color{gray}\vrule}*{7}{r}}
    \toprule
    Objective & Variant & \multicolumn{7}{c!{\color{gray}\vrule}}{PU} & \multicolumn{7}{c}{FO} \\
    \cmidrule(lr){3-9}\cmidrule(lr){10-16}
    & & A$\to$D & A$\to$W & D$\to$A & D$\to$W & W$\to$A & W$\to$D & Avg. & A$\to$D & A$\to$W & D$\to$A & D$\to$W & W$\to$A & W$\to$D & Avg. \\
    \midrule
    \multicolumn{16}{l}{\textit{Controlled adaptation}} \\
    -- & Source-only & 77.51 & 71.07 & 61.61 & 93.21 & 63.10 & 97.59 & 77.35 & 79.52 & 72.20 & 60.81 & 94.34 & 62.23 & 96.59 & 77.61 \\
    \addlinespace[1pt]
    SHOT & Full-dense & 77.11 & 76.73 & 66.58 & 95.97 & 61.72 & \gb{99.00} & 79.52 & 81.12 & \gb{84.53} & \gb{69.26} & \gb{96.86} & 63.44 & \gb{99.20} & \gb{82.40} \\
    SHOT & Candidate-dense & \gb{80.12} & 72.58 & 64.70 & 94.97 & \gb{65.45} & 97.99 & 79.30 & \gb{82.73} & 75.85 & 66.92 & 95.35 & \gb{66.77} & 97.79 & 80.90 \\
    SHOT & Random & 77.51 & 71.11 & 61.72 & 93.21 & 63.02 & \best{97.59} & 77.36 & 79.58 & 72.24 & 60.94 & 94.34 & 62.27 & \best{96.45} & 77.64 \\
    SHOT & Magnitude & 77.51 & 70.57 & 57.88 & 93.71 & 59.55 & 97.39 & 76.10 & 79.72 & 71.82 & 52.86 & 94.34 & 54.10 & 95.98 & 74.80 \\
\bottomrule
  \end{tabular}}
\end{table}

\begin{table}[H]
  \centering
  \scriptsize
  \caption{Office-31 accuracy (\%) for the DeiT-S/16 Transformer track at $\rho=0.001$. Standard OTTA references use the DeiT full and Transformer scopes. Bold values are best among Random, Magnitude, Saliency, and SDL within each objective; dark cells are best over the complete column. SDL rows are shaded.}
  \label{tab:office_transformer_b001}
  \setlength{\tabcolsep}{1.3pt}
  \renewcommand{\arraystretch}{0.82}
  \resizebox{\textwidth}{!}{%
  \begin{tabular}{ll*{7}{r}!{\color{gray}\vrule}*{7}{r}}
    \toprule
    Objective & Variant & \multicolumn{7}{c!{\color{gray}\vrule}}{PU} & \multicolumn{7}{c}{FO} \\
    \cmidrule(lr){3-9}\cmidrule(lr){10-16}
    & & A$\to$D & A$\to$W & D$\to$A & D$\to$W & W$\to$A & W$\to$D & Avg. & A$\to$D & A$\to$W & D$\to$A & D$\to$W & W$\to$A & W$\to$D & Avg. \\
    \midrule
    \multicolumn{16}{l}{\textit{Controlled adaptation}} \\
    -- & Source-only & 82.73 & 79.25 & 63.51 & 94.21 & 66.06 & 99.60 & 80.89 & 82.13 & 79.37 & 64.29 & 94.09 & 66.21 & 99.60 & 80.95 \\
    \addlinespace[1pt]
    SHOT & Full-dense & \gb{84.34} & \gb{83.40} & 63.65 & \gb{94.84} & \gb{67.94} & \gb{99.80} & \gb{82.33} & \gb{85.74} & \gb{85.66} & 63.51 & \gb{95.60} & \gb{68.23} & 99.80 & \gb{83.09} \\
    SHOT & Candidate-dense & 83.13 & 80.38 & \gb{64.00} & 94.21 & 66.74 & 99.60 & 81.34 & 83.94 & 81.13 & \gb{65.35} & 94.21 & 67.38 & \gb{100.00} & 82.00 \\
    SHOT & Random & 82.73 & 79.25 & 63.52 & \best{94.21} & 66.06 & \best{99.60} & 80.90 & 82.13 & 79.37 & \best{64.30} & \best{94.09} & 66.23 & 99.60 & 80.95 \\
    SHOT & Magnitude & 82.73 & 79.25 & 63.51 & \best{94.21} & 66.06 & \best{99.60} & 80.89 & 82.13 & 79.37 & 64.29 & \best{94.09} & 66.21 & 99.60 & 80.95 \\
\bottomrule
  \end{tabular}}
\end{table}

\begin{table}[H]
  \centering
  \scriptsize
  \caption{Office-31 accuracy (\%) for the ResNet FC track at $\rho=0.002$. Standard OTTA references use the ResNet full and FC scopes. Bold values are best among Random, Magnitude, Saliency, and SDL within each objective; dark cells are best over the complete column. SDL rows are shaded.}
  \label{tab:office_fc_b002}
  \setlength{\tabcolsep}{1.3pt}
  \renewcommand{\arraystretch}{0.82}
  \resizebox{\textwidth}{!}{%
  \begin{tabular}{ll*{7}{r}!{\color{gray}\vrule}*{7}{r}}
    \toprule
    Objective & Variant & \multicolumn{7}{c!{\color{gray}\vrule}}{PU} & \multicolumn{7}{c}{FO} \\
    \cmidrule(lr){3-9}\cmidrule(lr){10-16}
    & & A$\to$D & A$\to$W & D$\to$A & D$\to$W & W$\to$A & W$\to$D & Avg. & A$\to$D & A$\to$W & D$\to$A & D$\to$W & W$\to$A & W$\to$D & Avg. \\
    \midrule
    \multicolumn{16}{l}{\textit{Controlled adaptation}} \\
    -- & Source-only & 77.51 & 71.07 & 61.61 & 93.21 & 63.10 & 97.59 & 77.35 & 79.52 & 72.20 & 60.81 & 94.34 & 62.23 & 96.59 & 77.61 \\
    \addlinespace[1pt]
    SHOT & Full-dense & 77.11 & 76.73 & 66.58 & 95.97 & 61.72 & \gb{99.00} & 79.52 & 81.12 & \gb{84.53} & \gb{69.26} & \gb{96.86} & 63.44 & \gb{99.20} & \gb{82.40} \\
    SHOT & Candidate-dense & 80.72 & 73.08 & 58.17 & 94.84 & 59.94 & 98.19 & 77.49 & 83.13 & 75.85 & 59.28 & 95.85 & 61.87 & 97.99 & 79.00 \\
    SHOT & Random & 77.51 & 70.98 & 61.68 & 93.21 & 63.13 & 97.59 & 77.35 & 79.32 & 72.20 & 60.99 & 94.34 & 62.29 & 96.59 & 77.62 \\
    SHOT & Magnitude & 77.51 & 71.07 & 61.61 & 93.21 & 63.10 & 97.59 & 77.35 & 79.52 & 72.20 & 61.06 & 94.34 & 62.30 & 96.59 & 77.67 \\
\bottomrule
  \end{tabular}}
\end{table}

\begin{table}[H]
  \centering
  \scriptsize
  \caption{Office-31 accuracy (\%) for the ResNet Conv track at $\rho=0.002$. Standard OTTA references use the ResNet full and Conv scopes. Bold values are best among Random, Magnitude, Saliency, and SDL within each objective; dark cells are best over the complete column. SDL rows are shaded.}
  \label{tab:office_conv_b002}
  \setlength{\tabcolsep}{1.3pt}
  \renewcommand{\arraystretch}{0.82}
  \resizebox{\textwidth}{!}{%
  \begin{tabular}{ll*{7}{r}!{\color{gray}\vrule}*{7}{r}}
    \toprule
    Objective & Variant & \multicolumn{7}{c!{\color{gray}\vrule}}{PU} & \multicolumn{7}{c}{FO} \\
    \cmidrule(lr){3-9}\cmidrule(lr){10-16}
    & & A$\to$D & A$\to$W & D$\to$A & D$\to$W & W$\to$A & W$\to$D & Avg. & A$\to$D & A$\to$W & D$\to$A & D$\to$W & W$\to$A & W$\to$D & Avg. \\
    \midrule
    \multicolumn{16}{l}{\textit{Controlled adaptation}} \\
    -- & Source-only & 77.51 & 71.07 & 61.61 & 93.21 & 63.10 & 97.59 & 77.35 & 79.52 & 72.20 & 60.81 & 94.34 & 62.23 & 96.59 & 77.61 \\
    \addlinespace[1pt]
    SHOT & Full-dense & 77.11 & 76.73 & 66.58 & 95.97 & 61.72 & \gb{99.00} & 79.52 & 81.12 & \gb{84.53} & \gb{69.26} & \gb{96.86} & 63.44 & \gb{99.20} & \gb{82.40} \\
    SHOT & Candidate-dense & \gb{80.12} & 72.58 & 64.70 & 94.97 & \gb{65.45} & 97.99 & 79.30 & \gb{82.73} & 75.85 & 66.92 & 95.35 & \gb{66.77} & 97.79 & 80.90 \\
    SHOT & Random & 77.51 & 71.11 & 61.70 & 93.25 & \best{63.13} & \best{97.59} & 77.38 & 79.58 & 72.24 & 61.05 & 94.34 & \best{62.34} & \best{96.45} & 77.67 \\
    SHOT & Magnitude & 77.91 & 70.31 & 56.85 & 93.71 & 58.70 & 97.39 & 75.81 & 79.52 & 71.95 & 52.43 & 93.96 & 54.42 & 95.78 & 74.68 \\
\bottomrule
  \end{tabular}}
\end{table}

\begin{table}[H]
  \centering
  \scriptsize
  \caption{Office-31 accuracy (\%) for the DeiT-S/16 Transformer track at $\rho=0.002$. Standard OTTA references use the DeiT full and Transformer scopes. Bold values are best among Random, Magnitude, Saliency, and SDL within each objective; dark cells are best over the complete column. SDL rows are shaded.}
  \label{tab:office_transformer_b002}
  \setlength{\tabcolsep}{1.3pt}
  \renewcommand{\arraystretch}{0.82}
  \resizebox{\textwidth}{!}{%
  \begin{tabular}{ll*{7}{r}!{\color{gray}\vrule}*{7}{r}}
    \toprule
    Objective & Variant & \multicolumn{7}{c!{\color{gray}\vrule}}{PU} & \multicolumn{7}{c}{FO} \\
    \cmidrule(lr){3-9}\cmidrule(lr){10-16}
    & & A$\to$D & A$\to$W & D$\to$A & D$\to$W & W$\to$A & W$\to$D & Avg. & A$\to$D & A$\to$W & D$\to$A & D$\to$W & W$\to$A & W$\to$D & Avg. \\
    \midrule
    \multicolumn{16}{l}{\textit{Controlled adaptation}} \\
    -- & Source-only & 82.73 & 79.25 & 63.51 & 94.21 & 66.06 & 99.60 & 80.89 & 82.13 & 79.37 & 64.29 & 94.09 & 66.21 & 99.60 & 80.95 \\
    \addlinespace[1pt]
    SHOT & Full-dense & \gb{84.34} & \gb{83.40} & 63.65 & \gb{94.84} & \gb{67.94} & \gb{99.80} & \gb{82.33} & \gb{85.74} & \gb{85.66} & 63.51 & \gb{95.60} & \gb{68.23} & 99.80 & \gb{83.09} \\
    SHOT & Candidate-dense & 83.13 & 80.38 & \gb{64.00} & 94.21 & 66.74 & 99.60 & 81.34 & 83.94 & 81.13 & \gb{65.35} & 94.21 & 67.38 & \gb{100.00} & 82.00 \\
    SHOT & Random & 82.73 & 79.25 & 63.52 & \best{94.21} & 66.06 & \best{99.60} & 80.90 & 82.13 & 79.37 & \best{64.31} & \best{94.09} & 66.24 & \best{99.60} & 80.96 \\
    SHOT & Magnitude & 82.73 & 79.25 & 63.51 & \best{94.21} & 66.06 & \best{99.60} & 80.89 & 82.13 & 79.37 & 64.29 & \best{94.09} & 66.21 & \best{99.60} & 80.95 \\
\bottomrule
  \end{tabular}}
\end{table}

\section{Complete VisDA-C Results}
\label{sec:appendix_visda_results}
The main text reports the Transformer track at $\rho=0.001$; this section
provides the complete class-wise sweep over all three architectures and all
three budgets. PU and FO are reported side by side in each table.

Across the full sweep, SDL improves mAcc over the strongest sparse selector in
every SHOT and COME comparison in the FC and Conv tracks. For SHOT, the
PU/FO gains at $\rho=0.0005$ and $\rho=0.001$ are 3.69/5.19 and 2.61/3.75
points in the FC track, and 1.25/1.78 and 1.64/2.84 points in the Conv track.
At $\rho=0.002$, the corresponding gains remain positive at 3.08/4.80 and
2.55/3.83 points. COME is less sensitive to the budget, but SDL retains a
positive aggregate margin throughout both ResNet tracks.

The Transformer sweep separates the two objectives more strongly. Under SHOT,
SDL's PU/FO margins increase from 4.91/8.74 points at $\rho=0.0005$ to
8.18/14.29 at the main $\rho=0.001$ setting, and remain large at 11.08/12.94
points for $\rho=0.002$. FO is not monotonic across the last two budgets, but
every budget exposes a much stronger subspace than the static selectors. Under
COME, every sparse variant remains within 0.03 mAcc across the sweep. Thus,
additional support expands what SDL can recover from the SHOT signal, while it
has little effect when COME produces an almost inactive Transformer update.

\begin{table}[H]
  \centering
  \scriptsize
  \caption{VisDA-C class accuracy (\%) for the ResNet FC track at $\rho=0.0005$. PU and FO are reported side by side. Standard OTTA references use the ResNet full and FC scopes. Bold values are best among Random, Magnitude, Saliency, and SDL within each objective; dark cells are best over the complete column. SDL rows are shaded.}
  \label{tab:visda_fc_b0005}
  \setlength{\tabcolsep}{0.55pt}
  \renewcommand{\arraystretch}{0.82}
  \resizebox{\textwidth}{!}{%
\begin{tabular}{ll*{13}{r}!{\color{gray}\vrule}*{13}{r}}
    \toprule
    Objective & Variant & \multicolumn{13}{c!{\color{gray}\vrule}}{PU} & \multicolumn{13}{c}{FO} \\
    \cmidrule(lr){3-15}\cmidrule(lr){16-28}
    & & Aero. & Bike & Bus & Car & Horse & Knife & Moto. & Person & Plant & Skate & Train & Truck & mAcc & Aero. & Bike & Bus & Car & Horse & Knife & Moto. & Person & Plant & Skate & Train & Truck & mAcc \\
    \midrule
    \multicolumn{28}{l}{\textit{Controlled adaptation}} \\
    -- & Source-only & 54.22 & 29.18 & 49.40 & 74.76 & 65.70 & 4.43 & 76.38 & 21.57 & 67.77 & 47.04 & 77.60 & 6.47 & 47.88 & 53.73 & 28.84 & 50.43 & 75.00 & 66.40 & 4.67 & 76.31 & 21.88 & 68.02 & 48.58 & 78.33 & 6.36 & 48.21 \\
    \addlinespace[1pt]
    SHOT & Full-dense & \gb{94.02} & \gb{60.72} & 83.86 & 58.19 & 88.45 & 68.24 & 84.02 & 62.27 & \gb{75.56} & 61.20 & 82.08 & 26.60 & \gb{70.44} & \gb{94.84} & \gb{64.23} & 84.80 & 61.51 & \gb{90.39} & \gb{77.06} & \gb{86.40} & \gb{67.90} & \gb{79.53} & 64.62 & 83.03 & 26.35 & \gb{73.39} \\
    SHOT & Candidate-dense & 57.32 & 11.19 & 79.21 & 65.55 & 71.41 & 0.77 & 86.99 & 15.30 & 39.26 & \gb{68.52} & 69.14 & 0.67 & 47.11 & 60.89 & 12.78 & 81.19 & 65.10 & 74.14 & 0.10 & 86.30 & 26.00 & 37.94 & \gb{72.91} & 70.56 & 0.32 & 49.02 \\
    SHOT & Random & 54.20 & 29.10 & 49.52 & 74.76 & 65.69 & 4.43 & 76.51 & 21.52 & 67.66 & 46.95 & \best{77.57} & 6.47 & 47.87 & 53.72 & 28.71 & 50.68 & 74.99 & 66.43 & 4.67 & 76.38 & 21.91 & \best{67.85} & 48.50 & \best{78.27} & 6.30 & 48.20 \\
    SHOT & Magnitude & 54.22 & 29.12 & 49.55 & 74.76 & 65.76 & 4.43 & 76.50 & 21.50 & 67.64 & 47.00 & \best{77.57} & 6.47 & 47.88 & 53.73 & 28.72 & \best{50.73} & 74.95 & 66.51 & 4.67 & 76.38 & 21.80 & 67.82 & \best{48.53} & 78.23 & 6.33 & 48.20 \\
\bottomrule
  \end{tabular}}
\end{table}

\begin{table}[H]
  \centering
  \scriptsize
  \caption{VisDA-C class accuracy (\%) for the ResNet Conv track at $\rho=0.0005$. PU and FO are reported side by side. Standard OTTA references use the ResNet full and Conv scopes. Bold values are best among Random, Magnitude, Saliency, and SDL within each objective; dark cells are best over the complete column. SDL rows are shaded.}
  \label{tab:visda_conv_b0005}
  \setlength{\tabcolsep}{0.55pt}
  \renewcommand{\arraystretch}{0.82}
  \resizebox{\textwidth}{!}{%
  \begin{tabular}{ll*{13}{r}!{\color{gray}\vrule}*{13}{r}}
    \toprule
    Objective & Variant & \multicolumn{13}{c!{\color{gray}\vrule}}{PU} & \multicolumn{13}{c}{FO} \\
    \cmidrule(lr){3-15}\cmidrule(lr){16-28}
    & & Aero. & Bike & Bus & Car & Horse & Knife & Moto. & Person & Plant & Skate & Train & Truck & mAcc & Aero. & Bike & Bus & Car & Horse & Knife & Moto. & Person & Plant & Skate & Train & Truck & mAcc \\
    \midrule
    \multicolumn{28}{l}{\textit{Controlled adaptation}} \\
    -- & Source-only & 54.22 & 29.18 & 49.40 & 74.76 & 65.70 & 4.43 & 76.38 & 21.57 & 67.77 & 47.04 & 77.60 & 6.47 & 47.88 & 53.73 & 28.84 & 50.43 & 75.00 & 66.40 & 4.67 & 76.31 & 21.88 & 68.02 & 48.58 & 78.33 & 6.36 & 48.21 \\
    \addlinespace[1pt]
    SHOT & Full-dense & \gb{94.02} & \gb{60.72} & \gb{83.86} & 58.19 & 88.45 & 68.24 & 84.02 & 62.27 & \gb{75.56} & 61.20 & 82.08 & 26.60 & \gb{70.44} & \gb{94.84} & \gb{64.23} & \gb{84.80} & 61.51 & \gb{90.39} & \gb{77.06} & \gb{86.40} & \gb{67.90} & \gb{79.53} & \gb{64.62} & 83.03 & 26.35 & \gb{73.39} \\
    SHOT & Candidate-dense & 60.83 & 36.37 & 77.48 & 64.70 & 76.15 & 1.83 & 83.16 & 40.62 & 58.58 & \gb{64.27} & 70.52 & 13.54 & 54.01 & 63.16 & 58.70 & 76.78 & 57.58 & 77.38 & 1.30 & 80.25 & 54.30 & 60.83 & 63.57 & 74.29 & \gb{29.65} & 58.15 \\
    SHOT & Random & 54.43 & \best{29.03} & 50.02 & 74.70 & 65.78 & \best{4.43} & 76.50 & 21.52 & \best{67.88} & 47.01 & 77.40 & \best{6.44} & 47.93 & 53.99 & \best{28.77} & 51.23 & 74.84 & 66.60 & \best{4.71} & 76.39 & 21.77 & \best{68.21} & 48.33 & 78.11 & \best{6.34} & 48.27 \\
    SHOT & Magnitude & 54.53 & 26.04 & \best{50.30} & 74.76 & 69.50 & 3.95 & 78.69 & 19.85 & 67.22 & 47.22 & \best{77.45} & 5.35 & 47.91 & 54.14 & 22.91 & \best{51.24} & 74.90 & 72.35 & 3.57 & 80.26 & 18.57 & 67.09 & 48.22 & \best{78.21} & 4.40 & 47.99 \\
\bottomrule
  \end{tabular}}
\end{table}

\begin{table}[H]
  \centering
  \scriptsize
  \caption{VisDA-C class accuracy (\%) for the DeiT-S/16 Transformer track at $\rho=0.0005$. PU and FO are reported side by side. Standard OTTA references use the DeiT full and Transformer scopes. Bold values are best among Random, Magnitude, Saliency, and SDL within each objective; dark cells are best over the complete column. SDL rows are shaded.}
  \label{tab:visda_transformer_b0005}
  \setlength{\tabcolsep}{0.55pt}
  \renewcommand{\arraystretch}{0.82}
  \resizebox{\textwidth}{!}{%
  \begin{tabular}{ll*{13}{r}!{\color{gray}\vrule}*{13}{r}}
    \toprule
    Objective & Variant & \multicolumn{13}{c!{\color{gray}\vrule}}{PU} & \multicolumn{13}{c}{FO} \\
    \cmidrule(lr){3-15}\cmidrule(lr){16-28}
    & & Aero. & Bike & Bus & Car & Horse & Knife & Moto. & Person & Plant & Skate & Train & Truck & mAcc & Aero. & Bike & Bus & Car & Horse & Knife & Moto. & Person & Plant & Skate & Train & Truck & mAcc \\
    \midrule
    \multicolumn{28}{l}{\textit{Controlled adaptation}} \\
    -- & Source-only & 75.86 & 8.81 & 29.25 & 74.90 & 60.29 & 24.00 & 66.20 & 16.27 & 73.95 & 40.90 & 82.60 & 10.85 & 46.99 & 75.64 & 9.12 & 29.42 & 74.84 & 59.99 & 26.31 & 66.30 & 16.02 & 73.82 & 40.64 & 82.67 & 10.71 & 47.12 \\
    \addlinespace[1pt]
    SHOT & Full-dense & 79.98 & \gb{43.02} & 62.17 & 40.24 & 66.42 & \gb{51.13} & 66.99 & \gb{23.15} & \gb{80.37} & 55.55 & 78.21 & \gb{35.04} & \gb{56.86} & 80.94 & \gb{71.77} & 71.28 & 36.33 & 75.14 & \gb{75.86} & 59.54 & \gb{43.62} & 76.52 & 46.34 & 76.94 & \gb{36.73} & \gb{62.58} \\
    SHOT & Candidate-dense & \gb{81.65} & 9.24 & 49.47 & 60.34 & 64.93 & 20.24 & 69.69 & 15.93 & 77.14 & 48.01 & \gb{85.25} & 22.39 & 50.35 & \gb{84.48} & 10.39 & 62.62 & 50.51 & 70.58 & 18.51 & 70.86 & 17.43 & \gb{79.07} & 56.73 & \gb{85.27} & 28.88 & 52.94 \\
    SHOT & Random & 75.85 & \best{8.81} & 29.27 & 74.87 & 60.29 & 23.95 & 66.24 & \best{16.29} & 73.95 & 40.89 & \best{82.61} & 10.86 & 46.99 & 75.65 & \best{9.13} & 29.42 & 74.81 & 60.02 & 26.31 & 66.32 & \best{16.02} & 73.82 & 40.64 & \best{82.70} & 10.80 & 47.14 \\
    SHOT & Magnitude & 75.86 & \best{8.81} & 29.25 & 74.89 & 60.29 & 24.00 & 66.24 & 16.27 & 73.95 & 40.86 & 82.60 & 10.85 & 46.99 & 75.64 & 9.12 & 29.42 & 74.87 & 59.97 & 26.31 & 66.29 & \best{16.02} & 73.82 & 40.64 & 82.67 & 10.71 & 47.12 \\
\bottomrule
  \end{tabular}}
\end{table}

\clearpage
\begin{table}[H]
  \centering
  \scriptsize
  \caption{VisDA-C class accuracy (\%) for the ResNet FC track at $\rho=0.001$. PU and FO are reported side by side. Standard OTTA references use the ResNet full and FC scopes. Bold values are best among Random, Magnitude, Saliency, and SDL within each objective; dark cells are best over the complete column. SDL rows are shaded.}
  \label{tab:visda_fc_b001}
  \setlength{\tabcolsep}{0.55pt}
  \renewcommand{\arraystretch}{0.82}
  \resizebox{\textwidth}{!}{%
  \begin{tabular}{ll*{13}{r}!{\color{gray}\vrule}*{13}{r}}
    \toprule
    Objective & Variant & \multicolumn{13}{c!{\color{gray}\vrule}}{PU} & \multicolumn{13}{c}{FO} \\
    \cmidrule(lr){3-15}\cmidrule(lr){16-28}
    & & Aero. & Bike & Bus & Car & Horse & Knife & Moto. & Person & Plant & Skate & Train & Truck & mAcc & Aero. & Bike & Bus & Car & Horse & Knife & Moto. & Person & Plant & Skate & Train & Truck & mAcc \\
    \midrule
    \multicolumn{28}{l}{\textit{Controlled adaptation}} \\
    -- & Source-only & 54.22 & 29.18 & 49.40 & 74.76 & 65.70 & 4.43 & 76.38 & 21.57 & 67.77 & 47.04 & 77.60 & 6.47 & 47.88 & 53.73 & 28.84 & 50.43 & 75.00 & 66.40 & 4.67 & 76.31 & 21.88 & 68.02 & 48.58 & 78.33 & 6.36 & 48.21 \\
    \addlinespace[1pt]
    SHOT & Full-dense & \gb{94.02} & \gb{60.72} & 83.86 & 58.19 & 88.45 & 68.24 & 84.02 & 62.27 & \gb{75.56} & 61.20 & 82.08 & 26.60 & \gb{70.44} & \gb{94.84} & \gb{64.23} & 84.80 & 61.51 & \gb{90.39} & \gb{77.06} & \gb{86.40} & \gb{67.90} & \gb{79.53} & 64.62 & 83.03 & 26.35 & \gb{73.39} \\
    SHOT & Candidate-dense & 57.32 & 11.19 & 79.21 & 65.55 & 71.41 & 0.77 & 86.99 & 15.30 & 39.26 & \gb{68.52} & 69.14 & 0.67 & 47.11 & 60.89 & 12.78 & 81.19 & 65.10 & 74.14 & 0.10 & 86.30 & 26.00 & 37.94 & \gb{72.91} & 70.56 & 0.32 & 49.02 \\
    SHOT & Random & 54.18 & 29.02 & 49.68 & 74.76 & 65.65 & 4.43 & 76.57 & \best{21.50} & 67.60 & 46.92 & 77.56 & 6.46 & 47.86 & 53.68 & 28.60 & 50.93 & 74.99 & 66.45 & 4.67 & 76.42 & \best{21.82} & 67.74 & 48.44 & 78.25 & 6.27 & 48.19 \\
    SHOT & Magnitude & 54.25 & 29.01 & 49.68 & 74.73 & 65.70 & 4.43 & 76.64 & 21.48 & 67.53 & \best{47.04} & 77.57 & \best{6.47} & 47.88 & 53.70 & 28.60 & 50.96 & 74.95 & 66.60 & 4.67 & 76.57 & 21.70 & 67.66 & \best{48.62} & 78.23 & \best{6.33} & 48.22 \\
\bottomrule
  \end{tabular}}
\end{table}

\begin{table}[H]
  \centering
  \scriptsize
  \caption{VisDA-C class accuracy (\%) for the ResNet Conv track at $\rho=0.001$. PU and FO are reported side by side. Standard OTTA references use the ResNet full and Conv scopes. Bold values are best among Random, Magnitude, Saliency, and SDL within each objective; dark cells are best over the complete column. SDL rows are shaded.}
  \label{tab:visda_conv_b001}
  \setlength{\tabcolsep}{0.55pt}
  \renewcommand{\arraystretch}{0.82}
  \resizebox{\textwidth}{!}{%
  \begin{tabular}{ll*{13}{r}!{\color{gray}\vrule}*{13}{r}}
    \toprule
    Objective & Variant & \multicolumn{13}{c!{\color{gray}\vrule}}{PU} & \multicolumn{13}{c}{FO} \\
    \cmidrule(lr){3-15}\cmidrule(lr){16-28}
    & & Aero. & Bike & Bus & Car & Horse & Knife & Moto. & Person & Plant & Skate & Train & Truck & mAcc & Aero. & Bike & Bus & Car & Horse & Knife & Moto. & Person & Plant & Skate & Train & Truck & mAcc \\
    \midrule
    \multicolumn{28}{l}{\textit{Controlled adaptation}} \\
    -- & Source-only & 54.22 & 29.18 & 49.40 & 74.76 & 65.70 & 4.43 & 76.38 & 21.57 & 67.77 & 47.04 & 77.60 & 6.47 & 47.88 & 53.73 & 28.84 & 50.43 & 75.00 & 66.40 & 4.67 & 76.31 & 21.88 & 68.02 & 48.58 & 78.33 & 6.36 & 48.21 \\
    \addlinespace[1pt]
    SHOT & Full-dense & \gb{94.02} & \gb{60.72} & \gb{83.86} & 58.19 & 88.45 & 68.24 & 84.02 & 62.27 & \gb{75.56} & 61.20 & 82.08 & 26.60 & \gb{70.44} & \gb{94.84} & \gb{64.23} & \gb{84.80} & 61.51 & \gb{90.39} & \gb{77.06} & 86.40 & \gb{67.90} & \gb{79.53} & \gb{64.62} & 83.03 & 26.35 & \gb{73.39} \\
    SHOT & Candidate-dense & 60.83 & 36.37 & 77.48 & 64.70 & 76.15 & 1.83 & 83.16 & 40.62 & 58.58 & \gb{64.27} & 70.52 & 13.54 & 54.01 & 63.16 & 58.70 & 76.78 & 57.58 & 77.38 & 1.30 & 80.25 & 54.30 & 60.83 & 63.57 & 74.29 & \gb{29.65} & 58.15 \\
    SHOT & Random & 54.42 & \best{29.02} & \best{50.03} & 74.70 & 65.78 & \best{4.43} & 76.54 & 21.52 & 67.83 & 47.01 & \best{77.38} & \best{6.45} & 47.93 & 54.00 & 28.75 & \best{51.25} & 74.82 & 66.58 & \best{4.69} & 76.42 & 21.79 & 68.19 & 48.43 & \best{78.10} & \best{6.37} & 48.28 \\
    SHOT & Magnitude & 54.42 & 25.81 & 48.66 & 75.40 & 70.47 & 3.71 & 78.04 & 19.73 & 69.27 & \best{49.10} & 76.37 & 5.05 & 48.00 & 54.11 & 22.45 & 48.63 & 75.70 & 73.50 & 3.13 & 79.09 & 18.48 & 70.32 & \best{51.34} & 76.46 & 3.71 & 48.08 \\
\bottomrule
  \end{tabular}}
\end{table}

\begin{table}[H]
  \centering
  \scriptsize
  \caption{VisDA-C class accuracy (\%) for the DeiT-S/16 Transformer track at $\rho=0.001$. PU and FO are reported side by side. Standard OTTA references use the DeiT full and Transformer scopes. Bold values are best among Random, Magnitude, Saliency, and SDL within each objective; dark cells are best over the complete column. SDL rows are shaded.}
  \label{tab:visda_transformer_b001}
  \setlength{\tabcolsep}{0.55pt}
  \renewcommand{\arraystretch}{0.82}
  \resizebox{\textwidth}{!}{%
  \begin{tabular}{ll*{13}{r}!{\color{gray}\vrule}*{13}{r}}
    \toprule
    Objective & Variant & \multicolumn{13}{c!{\color{gray}\vrule}}{PU} & \multicolumn{13}{c}{FO} \\
    \cmidrule(lr){3-15}\cmidrule(lr){16-28}
    & & Aero. & Bike & Bus & Car & Horse & Knife & Moto. & Person & Plant & Skate & Train & Truck & mAcc & Aero. & Bike & Bus & Car & Horse & Knife & Moto. & Person & Plant & Skate & Train & Truck & mAcc \\
    \midrule
    \multicolumn{28}{l}{\textit{Controlled adaptation}} \\
    -- & Source-only & 75.86 & 8.81 & 29.25 & 74.90 & 60.29 & 24.00 & 66.20 & 16.27 & 73.95 & 40.90 & 82.60 & 10.85 & 46.99 & 75.64 & 9.12 & 29.42 & 74.84 & 59.99 & 26.31 & 66.30 & 16.02 & 73.82 & 40.64 & 82.67 & 10.71 & 47.12 \\
    \addlinespace[1pt]
    SHOT & Full-dense & 79.98 & \gb{43.02} & \gb{62.17} & 40.24 & 66.42 & \gb{51.13} & 66.99 & \gb{23.15} & 80.37 & \gb{55.55} & 78.21 & \gb{35.04} & \gb{56.86} & 80.94 & \gb{71.77} & \gb{71.28} & 36.33 & 75.14 & 75.86 & 59.54 & \gb{43.62} & 76.52 & 46.34 & 76.94 & \gb{36.73} & \gb{62.58} \\
    SHOT & Candidate-dense & 81.65 & 9.24 & 49.47 & 60.34 & 64.93 & 20.24 & 69.69 & 15.93 & 77.14 & 48.01 & \gb{85.25} & 22.39 & 50.35 & \gb{84.48} & 10.39 & 62.62 & 50.51 & 70.58 & 18.51 & \gb{70.86} & 17.43 & 79.07 & \gb{56.73} & 85.27 & 28.88 & 52.94 \\
    SHOT & Random & 75.84 & 8.81 & 29.27 & 74.86 & 60.29 & 23.98 & 66.23 & \best{16.28} & 73.96 & 40.89 & 82.61 & 10.87 & 46.99 & 75.67 & 9.13 & 29.44 & 74.81 & 60.01 & 26.31 & 66.35 & \best{16.05} & 73.83 & 40.64 & 82.69 & 10.81 & 47.15 \\
    SHOT & Magnitude & 75.84 & 8.81 & 29.25 & 74.91 & 60.29 & 24.00 & 66.22 & 16.27 & 73.93 & 40.86 & 82.60 & 10.85 & 46.98 & 75.64 & 9.12 & 29.42 & 74.87 & 59.97 & 26.31 & 66.30 & 16.02 & 73.82 & 40.64 & 82.67 & 10.71 & 47.13 \\
\bottomrule
  \end{tabular}}
\end{table}

\clearpage
\paragraph{Budget $\rho=0.002$.}\leavevmode\par
\begin{table}[H]
  \centering
  \scriptsize
  \caption{VisDA-C class accuracy (\%) for the ResNet FC track at $\rho=0.002$. PU and FO are reported side by side. Standard OTTA references use the ResNet full and FC scopes. Bold values are best among Random, Magnitude, Saliency, and SDL within each objective; dark cells are best over the complete column. SDL rows are shaded.}
  \label{tab:visda_fc_b002}
  \setlength{\tabcolsep}{0.55pt}
  \renewcommand{\arraystretch}{0.82}
  \resizebox{\textwidth}{!}{%
  \begin{tabular}{ll*{13}{r}!{\color{gray}\vrule}*{13}{r}}
    \toprule
    Objective & Variant & \multicolumn{13}{c!{\color{gray}\vrule}}{PU} & \multicolumn{13}{c}{FO} \\
    \cmidrule(lr){3-15}\cmidrule(lr){16-28}
    & & Aero. & Bike & Bus & Car & Horse & Knife & Moto. & Person & Plant & Skate & Train & Truck & mAcc & Aero. & Bike & Bus & Car & Horse & Knife & Moto. & Person & Plant & Skate & Train & Truck & mAcc \\
    \midrule
    \multicolumn{28}{l}{\textit{Controlled adaptation}} \\
    -- & Source-only & 54.22 & 29.18 & 49.40 & 74.76 & 65.70 & 4.43 & 76.38 & 21.57 & 67.77 & 47.04 & 77.60 & 6.47 & 47.88 & 53.73 & 28.84 & 50.43 & 75.00 & 66.40 & 4.67 & 76.31 & 21.88 & 68.02 & 48.58 & 78.33 & 6.36 & 48.21 \\
    \addlinespace[1pt]
    SHOT & Full-dense & \gb{94.02} & \gb{60.72} & 83.86 & 58.19 & 88.45 & 68.24 & 84.02 & 62.27 & \gb{75.56} & 61.20 & 82.08 & 26.60 & \gb{70.44} & \gb{94.84} & \gb{64.23} & 84.80 & 61.51 & \gb{90.39} & \gb{77.06} & \gb{86.40} & \gb{67.90} & \gb{79.53} & 64.62 & 83.03 & 26.35 & \gb{73.39} \\
    SHOT & Candidate-dense & 57.32 & 11.19 & 79.21 & 65.55 & 71.41 & 0.77 & 86.99 & 15.30 & 39.26 & \gb{68.52} & 69.14 & 0.67 & 47.11 & 60.89 & 12.78 & 81.19 & 65.10 & 74.14 & 0.10 & 86.30 & 26.00 & 37.94 & \gb{72.91} & 70.56 & 0.32 & 49.02 \\
    SHOT & Random & 54.18 & 28.84 & 49.99 & 74.74 & 65.61 & 4.43 & 76.75 & 21.45 & 67.44 & 46.87 & 77.54 & 6.45 & 47.86 & 53.69 & 28.45 & 51.31 & 75.00 & 66.42 & 4.67 & 76.71 & 21.63 & 67.50 & 48.25 & 78.23 & 6.18 & 48.17 \\
    SHOT & Magnitude & 54.20 & 28.86 & 49.96 & 74.71 & 65.61 & 4.43 & 76.81 & 21.45 & 67.42 & 47.04 & \best{77.55} & 6.45 & 47.88 & 53.70 & 28.43 & 51.24 & 74.97 & 66.45 & 4.67 & 76.83 & 21.50 & 67.55 & 48.31 & \best{78.26} & 6.24 & 48.18 \\
\bottomrule
  \end{tabular}}
\end{table}
\begin{table}[H]
  \centering
  \scriptsize
  \caption{VisDA-C class accuracy (\%) for the ResNet Conv track at $\rho=0.002$. PU and FO are reported side by side. Standard OTTA references use the ResNet full and Conv scopes. Bold values are best among Random, Magnitude, Saliency, and SDL within each objective; dark cells are best over the complete column. SDL rows are shaded.}
  \label{tab:visda_conv_b002}
  \setlength{\tabcolsep}{0.55pt}
  \renewcommand{\arraystretch}{0.82}
  \resizebox{\textwidth}{!}{%
  \begin{tabular}{ll*{13}{r}!{\color{gray}\vrule}*{13}{r}}
    \toprule
    Objective & Variant & \multicolumn{13}{c!{\color{gray}\vrule}}{PU} & \multicolumn{13}{c}{FO} \\
    \cmidrule(lr){3-15}\cmidrule(lr){16-28}
    & & Aero. & Bike & Bus & Car & Horse & Knife & Moto. & Person & Plant & Skate & Train & Truck & mAcc & Aero. & Bike & Bus & Car & Horse & Knife & Moto. & Person & Plant & Skate & Train & Truck & mAcc \\
    \midrule
    \multicolumn{28}{l}{\textit{Controlled adaptation}} \\
    -- & Source-only & 54.22 & 29.18 & 49.40 & 74.76 & 65.70 & 4.43 & 76.38 & 21.57 & 67.77 & 47.04 & 77.60 & 6.47 & 47.88 & 53.73 & 28.84 & 50.43 & 75.00 & 66.40 & 4.67 & 76.31 & 21.88 & 68.02 & 48.58 & 78.33 & 6.36 & 48.21 \\
    \addlinespace[1pt]
    SHOT & Full-dense & \gb{94.02} & \gb{60.72} & \gb{83.86} & 58.19 & 88.45 & 68.24 & 84.02 & 62.27 & \gb{75.56} & 61.20 & 82.08 & 26.60 & \gb{70.44} & \gb{94.84} & \gb{64.23} & \gb{84.80} & 61.51 & \gb{90.39} & 77.06 & \gb{86.40} & \gb{67.90} & 79.53 & \gb{64.62} & 83.03 & 26.35 & \gb{73.39} \\
    SHOT & Candidate-dense & 60.83 & 36.37 & 77.48 & 64.70 & 76.15 & 1.83 & 83.16 & 40.62 & 58.58 & \gb{64.27} & 70.52 & 13.54 & 54.01 & 63.16 & 58.70 & 76.78 & 57.58 & 77.38 & 1.30 & 80.25 & 54.30 & 60.83 & 63.57 & 74.29 & \gb{29.65} & 58.15 \\
    SHOT & Random & 54.48 & \best{29.01} & \best{50.26} & 74.71 & 65.83 & 4.40 & 76.50 & \best{21.53} & 67.82 & 47.01 & \best{77.35} & \best{6.40} & 47.94 & 54.05 & \best{28.77} & \best{51.66} & 74.89 & 66.87 & 4.69 & 76.38 & \best{21.78} & 68.13 & 48.38 & \best{78.02} & \best{6.29} & 48.33 \\
    SHOT & Magnitude & 54.55 & 25.41 & 47.57 & 75.41 & 71.35 & 3.71 & 78.74 & 20.98 & 68.87 & \best{49.72} & 76.56 & 5.73 & 48.22 & 54.42 & 21.58 & 46.31 & 75.72 & 74.67 & 3.18 & 79.97 & 20.90 & 69.40 & \best{52.04} & 76.44 & 5.17 & 48.32 \\
\bottomrule
  \end{tabular}}
\end{table}
\begin{table}[H]
  \centering
  \scriptsize
  \caption{VisDA-C class accuracy (\%) for the DeiT-S/16 Transformer track at $\rho=0.002$. PU and FO are reported side by side. Standard OTTA references use the DeiT full and Transformer scopes. Bold values are best among Random, Magnitude, Saliency, and SDL within each objective; dark cells are best over the complete column. SDL rows are shaded.}
  \label{tab:visda_transformer_b002}
  \setlength{\tabcolsep}{0.55pt}
  \renewcommand{\arraystretch}{0.82}
  \resizebox{\textwidth}{!}{%
  \begin{tabular}{ll*{13}{r}!{\color{gray}\vrule}*{13}{r}}
    \toprule
    Objective & Variant & \multicolumn{13}{c!{\color{gray}\vrule}}{PU} & \multicolumn{13}{c}{FO} \\
    \cmidrule(lr){3-15}\cmidrule(lr){16-28}
    & & Aero. & Bike & Bus & Car & Horse & Knife & Moto. & Person & Plant & Skate & Train & Truck & mAcc & Aero. & Bike & Bus & Car & Horse & Knife & Moto. & Person & Plant & Skate & Train & Truck & mAcc \\
    \midrule
    \multicolumn{28}{l}{\textit{Controlled adaptation}} \\
    -- & Source-only & 75.86 & 8.81 & 29.25 & 74.90 & 60.29 & 24.00 & 66.20 & 16.27 & 73.95 & 40.90 & 82.60 & 10.85 & 46.99 & 75.64 & 9.12 & 29.42 & 74.84 & 59.99 & 26.31 & 66.30 & 16.02 & 73.82 & 40.64 & 82.67 & 10.71 & 47.12 \\
    \addlinespace[1pt]
    SHOT & Full-dense & 79.98 & \gb{43.02} & 62.17 & 40.24 & 66.42 & 51.13 & 66.99 & \gb{23.15} & 80.37 & \gb{55.55} & 78.21 & \gb{35.04} & 56.86 & 80.94 & \gb{71.77} & 71.28 & 36.33 & 75.14 & 75.86 & 59.54 & \gb{43.62} & 76.52 & 46.34 & 76.94 & \gb{36.73} & \gb{62.58} \\
    SHOT & Candidate-dense & 81.65 & 9.24 & 49.47 & 60.34 & 64.93 & 20.24 & 69.69 & 15.93 & 77.14 & 48.01 & \gb{85.25} & 22.39 & 50.35 & 84.48 & 10.39 & 62.62 & 50.51 & 70.58 & 18.51 & \gb{70.86} & 17.43 & 79.07 & \gb{56.73} & \gb{85.27} & 28.88 & 52.94 \\
    SHOT & Random & 75.85 & 8.81 & 29.27 & 74.86 & 60.29 & 24.02 & 66.24 & \best{16.32} & 73.96 & 40.95 & \best{82.62} & 10.89 & 47.00 & 75.72 & 9.13 & 29.47 & 74.79 & 60.03 & 26.35 & 66.33 & \best{16.07} & 73.86 & \best{40.68} & \best{82.70} & 10.83 & 47.16 \\
    SHOT & Magnitude & 75.84 & 8.81 & 29.23 & 74.90 & 60.29 & 24.05 & 66.22 & 16.25 & 73.95 & 40.86 & 82.60 & 10.85 & 46.99 & 75.64 & 9.12 & 29.42 & \best{74.87} & 59.94 & 26.31 & 66.32 & 16.02 & 73.84 & 40.64 & 82.65 & 10.72 & 47.13 \\
\bottomrule
  \end{tabular}}
\end{table}

\end{document}